\documentclass[10pt,twocolumn,letterpaper]{article}

\PassOptionsToPackage{table}{xcolor}

\usepackage[pagenumbers]{cvpr}

\usepackage{booktabs}
\usepackage{graphicx}
\usepackage{xcolor}
\usepackage{colortbl}

\usepackage{tabularx}
\usepackage{array}
\usepackage{stfloats}
\newcolumntype{Y}{>{\centering\arraybackslash}X}

\definecolor{cvprblue}{rgb}{0.21,0.49,0.74}
\definecolor{groupgray}{RGB}{235,235,235}
\definecolor{linkc}{rgb}{0,0.44,0.74}
\definecolor{eqc}{rgb}{1,0,0}
\definecolor{lightgray}{gray}{0.9}
\definecolor{datasetgray}{RGB}{242,244,247}
\definecolor{oursblue}{RGB}{226,239,249}

\newcommand{\datasetrow}[1]{%
    \rowcolor{datasetgray}%
    \multicolumn{11}{c}{%
        \textbf{\textsc{#1}}%
    }\\
}

\newcommand{\compactdatasetrow}[1]{%
    \rowcolor{datasetgray}%
    \multicolumn{7}{c}{%
        \textbf{\textsc{#1}}%
    }\\
}

\usepackage[
    pagebackref,
    breaklinks,
    colorlinks,
    allcolors=cvprblue
]{hyperref}

\def\confName{CVPR}
\def\confYear{2027}

\title{Dual Teacher On-Policy Correction for Multi-Image Fine-Tuning}

\author{
Yu Li\textsuperscript{1*}\quad
Yong Liu\textsuperscript{2*}\quad
Ting Zhu\textsuperscript{2}\quad
Wen Xue\textsuperscript{2}\\
Zhuofan Xia\textsuperscript{2}\quad
Yujiu Yang\textsuperscript{1\textdagger}\quad
Yipeng Sun\textsuperscript{2\textdagger}\quad
Simiu Gu\textsuperscript{2}\quad
Zheng Li\textsuperscript{2}\\[4pt]
\textsuperscript{1}Tsinghua University\qquad
\textsuperscript{2}JD.com
}

\begin{document}

% \maketitle
% \input{sec/0_abstract}    
% \input{sec/1_intro}
% \input{sec/2_related_work}
% \input{sec/3_method}
% \input{sec/4_experiment}
% \input{sec/5_conclusion}

% \section*{LLM Usage Statement}
% We used ChatGPT (OpenAI) to assist with language editing and polishing, including improvements to wording, grammar, and clarity. Qwen3-VL-32B-Instruct was used for data filtering and captioning, Gemini 3.1 Pro for test-prompt generation and face-consistency evaluation, and GPT-5.5 for other evaluation dimensions, as detailed in the paper. The authors take full responsibility for the manuscript, experimental results, and scientific conclusions.

% % [Complete the disclosure before submission.]

% {
%     \small
%     \bibliographystyle{ieeenat_fullname}
%     \bibliography{main}
% }

% \input{sec/6_suppl}

\maketitle

\begingroup
\renewcommand{\thefootnote}{\fnsymbol{footnote}}
\footnotetext[1]{Equal contribution.}
\footnotetext[2]{Corresponding authors.}
\endgroup

\begin{abstract}
Visual storytelling and product presentation rely on coherent image sets that preserve subject identity across diverse scenes and viewpoints.
However, independent sampling from single-image generators often leads to identity drift and poor cross-output consistency.
% To address this issue, we propose an SFT--OPD framework that adapts pretrained image generators to jointly produce multiple outputs within a shared denoising process.
To address this issue, we propose an SFT--OPD framework that adapts pretrained image generators to produce multiple outputs through joint denoising.
We first learn cross-image dependencies through supervised fine-tuning (SFT) on high-quality real-world image groups.
We propose reference dropping to promote information exchange among noisy outputs and select a suitable reference RoPE offset to reduce positional bias while preserving reference fidelity.
Despite these gains, multi-image SFT can shift the model away from its pretrained single-image distribution and degrade foundational capabilities.
To mitigate this shift, we introduce dual-teacher on-policy distillation (OPD), integrating the generation prior of a frozen single-image base teacher with the consistency knowledge of an evolving multi-image teacher initialized from SFT.
The teachers provide noise-dependent supervision on the same student-generated states.
Experiments with Qwen-Image-Edit-2511 and Qwen-Image-2.1 on human- and object-reference benchmarks demonstrate improved cross-output consistency while largely preserving the base models' foundational capabilities.
\end{abstract}

\section{Introduction}
\label{sec:intro}

\begin{figure*}[!t]
    \centering
    \includegraphics[width=\textwidth]{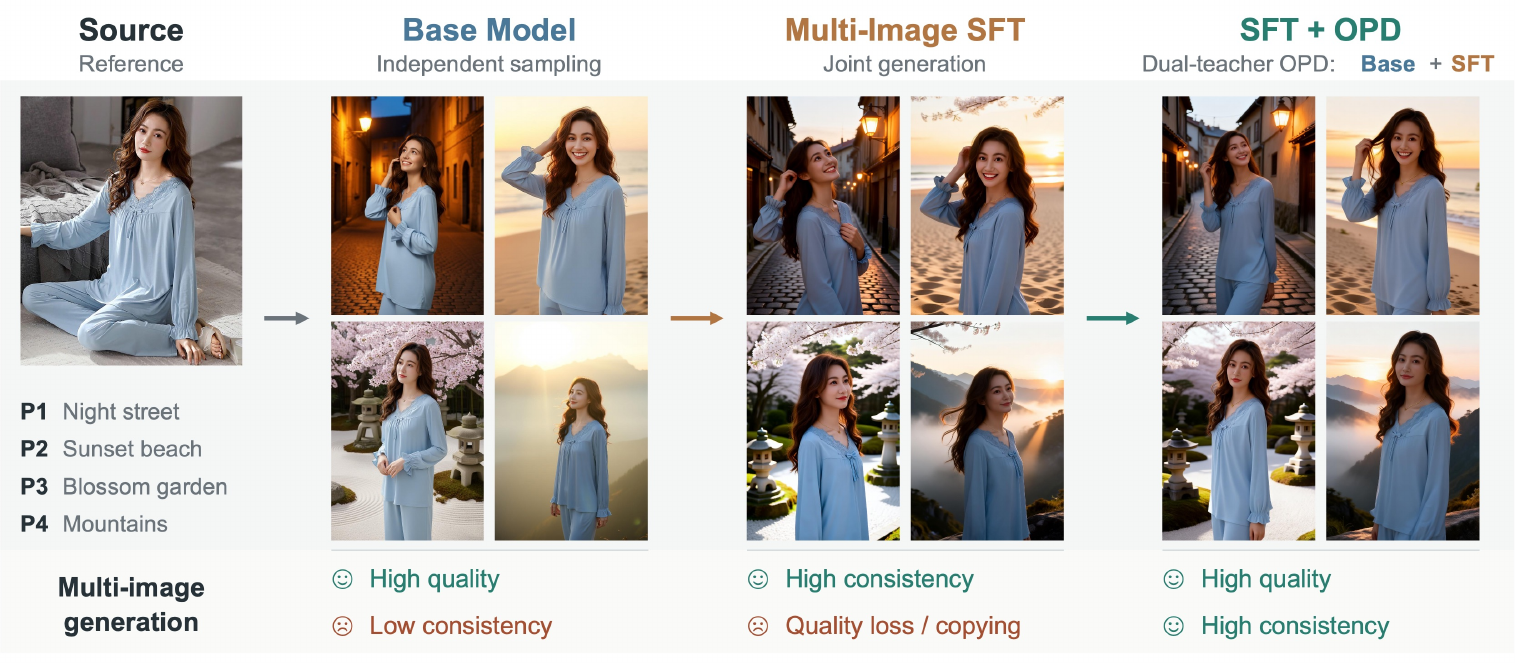}
    \vspace{-1.5em}
    \caption{Given a reference image and multiple prompts, multi-image generation produces images with shared characteristics. Independent sampling from a single-image model yields low consistency. Multi-image SFT improves consistency through shared attention but may shift the generation distribution. Our SFT--OPD framework improves consistency while preserving the base model's foundational capabilities.}
    \label{fig:teaser}
\end{figure*}

Recent advances in image generation~\cite{ai2026mossimagetechnicalreport,cao2025hunyuanimage,seedream2025seedream,zhao2026qwen} have substantially improved visual quality, prompt adherence, and controllability. Despite these advances, most powerful image generation models still primarily target single-image generation. Many practical applications, however, require generating a set of related images that share visual characteristics~\cite{zhou2024storydiffusion,tewel2024training,hertz2024style}, a task termed \emph{multi-image generation}.
For example, images of the same person across different poses, viewpoints, and backgrounds should preserve identity and appearance while following distinct prompts.
Applying single-image models to this task typically involves repeated independent sampling, which can lead to variations in subject identity and appearance across outputs. Practical systems therefore often rely on verification, filtering, regeneration, or agent-based workflows to improve cross-image consistency. 
These auxiliary procedures introduce overhead without jointly modeling dependencies among the outputs within a shared generation process.

Attention~\cite{vaswani2017attention} offers a natural mechanism for modeling dependencies among multiple outputs. Video generation models~\cite{hacohen2026ltx,li2026adaviewplanner,li2026anchorworld,wan2025wan,wu2025hunyuanvideo,zhang2026horizondrive} already employ joint attention across frames, but primarily model continuous motion and scene evolution, whereas multi-image generation permits discrete changes in scene, composition, and semantics. This raises a direct question: can a pretrained single-image model similarly use cross-image attention to jointly generate consistent images while accommodating distinct prompts?

A natural starting point for multi-image adaptation is supervised fine-tuning (SFT). We curate 120k real-world image groups, each containing 3--5 related images, with one as the subject reference and the rest as generation targets. Inspired by shot-specific text routing in multi-shot video generation~\cite{qi2025mask, kara2025shotadapter}, we apply a strict image--text attention mask to reduce textual interference.
However, strong reference conditioning can limit information exchange among noisy targets, while reference positional encoding can introduce output-position bias. We therefore randomly drop the reference condition to encourage cross-image interaction and choose a suitable reference RoPE~\cite{su2024roformer} offset balancing positional bias and reference fidelity.

These designs help SFT learn the joint multi-image distribution. However, downstream adaptation and the lack of single-image supervision can shift the model away from its pretrained distribution, degrading foundational capabilities such as visual quality and reference fidelity (Figures~\ref{fig:teaser} and~\ref{fig:sft}).
Prior work~\cite{huang2025mv,li2026layoutdit,ma2025glyphdraw2,phunyaphibarn2026unconditional,xie2024carve3d,xue2026editing} has reported similar trade-offs between acquiring new task capabilities and retaining pretrained generation capabilities.

Rather than further scaling SFT, we introduce a targeted on-policy distillation (OPD) stage to correct this distribution shift.
OPD combines two complementary sources of supervision: a frozen base teacher that provides the high-quality single-image prior and a multi-image teacher initialized from SFT that captures cross-output dependencies.
The student is also initialized from SFT and generates its own denoising trajectories.
At each step, both teachers evaluate the same student state and provide weighted supervision.
To avoid constraining the student to the initial SFT distribution, we update the multi-image teacher using an exponential moving average of the student, allowing its supervision to evolve during training.
We further observe that structural consistency across outputs is primarily established at high noise levels, whereas fine-grained consistency emerges at low noise levels.
Accordingly, we use noise-dependent teacher weights, emphasizing the multi-image teacher at high noise and the base teacher at low noise to improve cross-output consistency and generation quality.

We evaluate our models on internal benchmarks and ViStoryBench~\cite{zhuang2026vistorybench} across four dimensions: input--output consistency, output--output consistency, image quality, and text alignment.
With Qwen-Image-Edit-2511~\cite{wu2025qwen} and Qwen-Image-2.1~\cite{qwen2026qwenimage21} as backbones, both SFT and OPD improve cross-output consistency, while OPD largely preserves the base models' foundational capabilities.
These results indicate that SFT establishes joint multi-image generation capability, while OPD further refines the learned distribution.
Our main contributions are summarized as follows:
\begin{itemize}
    \item We extend pretrained single-image generators to jointly produce image sets with shared characteristics under distinct prompts.
    
    \item We propose an SFT--OPD framework in which SFT establishes multi-image generation capability and dual-teacher OPD corrects the resulting distribution shift.
    
    \item Experiments across two backbones demonstrate improved cross-output consistency while largely preserving base models' foundational capabilities.
\end{itemize}

\section{Related Work}
\label{sec:formatting}

\subsection{Consistent Multi-Image Generation}

Existing work on consistent multi-image generation explores personalization, inference-time coordination, and joint generation. Personalization methods encode subjects through instance-level fine-tuning but generate images independently~\cite{ruiz2023dreambooth}. Training-free methods coordinate outputs through feature sharing and caching~\cite{hertz2024style,tewel2024training,zhou2024storydiffusion,hu2026storytailor}, spatial-grid refinement~\cite{akdemir2026plot}, or physics-informed attention~\cite{zhao2026realdiffusion}.
Joint-generation approaches employ shared token processing~\cite{huang2024groupdiffusiontransformersunsupervised}, task-specific LoRA adaptation~\cite{huang2024context}, or sparse relational attention for long-context consistency~\cite{wang2026lcg}. Other methods exploit video priors for consistent group editing~\cite{ma2026group}, storyboard generation~\cite{huang2026dreamshot}, and unified many-to-many image generation~\cite{Fu_2026_CVPR}.
Our work focuses on learning effective cross-image interaction during SFT while preserving the pretrained image generator's capabilities. Specifically, we address excessive reliance on clean reference images and output-position bias through reference dropping and reference-position design. We then introduce dual-teacher OPD, which supplements multi-image supervision with single-image supervision from the frozen base model to correct SFT-induced distribution shift while retaining cross-image consistency.

\subsection{On-Policy Distillation}

On-policy distillation (OPD) emerged in large language models to mitigate exposure bias from training students only on fixed sequences, and has since been extended to model merging, integrating complementary capabilities from multiple specialized models into a single student.
ImitKD~\cite{lin2020autoregressive} introduced student-generated sequences into autoregressive distillation, while MiniLLM~\cite{gu2024minillm} and GKD~\cite{agarwal2024policy} developed reverse-KL and flexible divergence-matching objectives on student rollouts. Speculative Knowledge Distillation~\cite{xu2025speculative} improves teacher-feedback efficiency through speculative sampling, and MOPD~\cite{ma2026mopd} consolidates knowledge from multiple specialized teachers into a single generalist student.
Recent work extends OPD to diffusion and flow-matching models. Flow-OPD~\cite{fang2026flow} and DiffusionOPD~\cite{li2026diffusionopd} integrate task experts through supervision on student-generated denoising trajectories. Any-OPD~\cite{fu2026any} supports distillation across heterogeneous architectures and latent spaces, while Self-OPD~\cite{zhang2026self} uses reward-guided self-exploration without external teachers, and DreOPD~\cite{lin2026dreopd} extends teacher matching to extrapolative post-training.

% Existing multi-teacher OPD methods typically route each sample or trajectory to a single task-specific teacher. In contrast, our method aims to correct the distribution shift introduced by multi-image SFT, jointly supervising each student state with a fixed base teacher and an EMA-updated multi-image teacher under noise-adaptive weighting.
\section{Method}
\label{sec:method}

\begin{figure*}[!t]
    \centering
    \includegraphics[width=\textwidth]{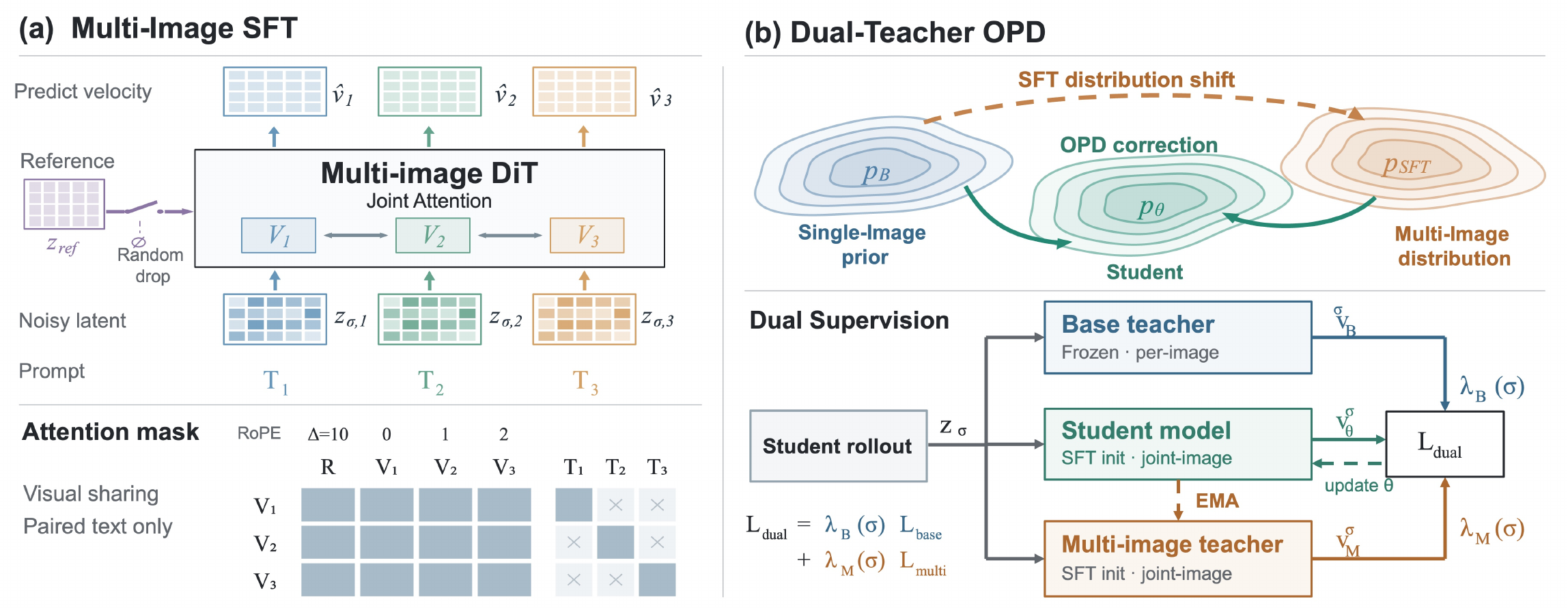}
    \vspace{-1.5em}
    \caption{Our SFT--OPD framework. (a) Multi-image SFT enables cross-image interaction through joint attention, with an attention mask preserving image-specific text control. (b) Dual-teacher OPD supervises the same student-generated states with frozen single-image base and EMA multi-image teachers to correct the distribution shift introduced by multi-image SFT while preserving cross-output consistency.}
    \label{fig:method}
\end{figure*}
\subsection{Problem Formulation}

Given a reference image $r$ and image-specific prompts
$\mathbf{c}=(c_1,\ldots,c_N)$, our goal is to generate a set of
images $\mathbf{x}=(x_1,\ldots,x_N)$ that preserves the shared
subject identity while satisfying each individual prompt. We consider
$N\in\{2,3,4\}$, with the subject appearing in different scenes,
poses, and compositions. Conventional pipelines generate each image
independently, corresponding to the factorized distribution
\begin{equation}
    \prod_{i=1}^{N} p_{\mathrm{base}}(x_i\mid r,c_i).
\end{equation}
Instead, we learn a conditional joint distribution
$p_\theta(\mathbf{x}\mid r,\mathbf{c})$, allowing the output images
to exchange information within the same denoising process. Our
training consists of two stages. Multi-image supervised fine-tuning
(SFT) first establishes cross-image consistency modeling, while
on-policy distillation (OPD) subsequently corrects the distribution
shift introduced by SFT and balances the pretrained model's
single-image capabilities with the adapted model's multi-image
behavior.

On-policy distillation trains the student on denoising states visited
by its own generative trajectory. Let
$p_\theta(\mathbf{z}_{t-1}\mid\mathbf{z}_t,\mathbf{c})$ and
$p_\phi(\mathbf{z}_{t-1}\mid\mathbf{z}_t,\mathbf{c})$ denote the
transition distributions of the student and teacher, respectively.
A general OPD objective can be written as
\begin{equation}
    \mathcal{L}_{\mathrm{OPD}}
    =
    \mathbb{E}_{\tau\sim p_\theta}
    \left[
        \sum_{t=1}^{T}
        D\!\left(
            p_\theta(\cdot\mid\mathbf{z}_t,\mathbf{c})
            \,\Vert\,
            p_\phi(\cdot\mid\mathbf{z}_t,\mathbf{c})
        \right)
    \right],
    \label{eq:opd_general}
\end{equation}
where $\tau=(\mathbf{z}_T,\ldots,\mathbf{z}_0)$ is a trajectory
sampled from the current student and $D$ measures the discrepancy
between their one-step transitions. For flow-matching models~\cite{lipman2022flow}, this
transition matching can be implemented as a weighted velocity
regression objective,
\begin{equation}
    \mathcal{L}_{\mathrm{OPD}}
    =
    \mathbb{E}_{\tau\sim p_\theta,\,t}
    \left[
        w(t)
        \left\|
            v_\theta(\mathbf{z}_t,t,\mathbf{c})
            -
            v_\phi(\mathbf{z}_t,t,\mathbf{c})
        \right\|_2^2
    \right].
    \label{eq:opd_velocity}
\end{equation}
Unlike offline distillation on fixed samples, OPD provides dense
teacher supervision on the states actually visited by the student,
thereby reducing the mismatch between the training and inference
distributions.

\subsection{Multi-Image Supervised Fine-Tuning}
\label{sec:multi_sft}

\noindent\textbf{Joint Multi-Image Modeling.}
As shown in Figure~\ref{fig:method}, we concatenate the patch tokens of all noisy output images and process them in a single DiT~\cite{peebles2023scalable} forward pass, together with the reference image and image-specific text conditions. The model predicts
one velocity tensor for each output:
\begin{equation}
    (\hat{v}_1,\ldots,\hat{v}_N)
    =
    v_\theta(\mathbf{z}_\sigma,\sigma;r,\mathbf{c}).
    \label{eq:joint_prediction}
\end{equation}
This joint computation enables visual information to be exchanged
across noisy output images. Meanwhile, each output should be
controlled only by its corresponding prompt. 
Let $\mathcal{V}_i$ and $\mathcal{T}_i$ denote the visual and text
tokens associated with output $i$, and let $\mathcal{V}_r$ denote the
reference tokens. The tokens visible to $\mathcal{V}_i$ are
\begin{equation}
    \mathcal{A}(\mathcal{V}_i)
    =
    \mathcal{V}_r
    \cup
    \left(\bigcup_{j=1}^{N}\mathcal{V}_j\right)
    \cup
    \mathcal{T}_i .
    \label{eq:attention_routing}
\end{equation}
Therefore, each output can attend to all visual tokens but only its
own text tokens; $\mathcal{T}_j$ is masked when $j\neq i$. This
reduces instruction interference without disrupting cross-image
visual communication.

\noindent\textbf{Reference Image Drop.}
A clean reference image provides a strong shared condition, making it
difficult for the model to learn information exchange among noisy
target images. During SFT, we therefore remove the reference condition
with probability $p$, including both its latent tokens and visual
conditioning in the text encoder. Without this shared visual anchor,
the model is forced to recover subject information from the other
noisy targets, thereby strengthening cross-image interaction and
output consistency.

\noindent\textbf{Frame-Axis Rotary Positions.}
We use three-axis rotary positional embeddings (RoPE~\cite{su2024roformer}) to distinguish images while preserving their spatial coordinates. Output
images take consecutive frame-axis positions starting from zero, while the reference image is placed at an offset
$\Delta$. Specifically, for a patch at spatial location $(h,w)$, we
define
\begin{equation}
    \mathbf{p}_{i,h,w}=(i-1,h,w),
    \qquad
    \mathbf{p}_{r,h,w}=(\Delta,h,w),
    \label{eq:rope_coordinates}
\end{equation}
where $i\in\{1,\ldots,N\}$ indexes the output images. A small offset
causes the relative distance to the reference to vary across outputs, introducing an undesirable positional bias among
otherwise symmetric target images. Conversely, a large
offset over-separates the reference and output tokens, weakening
reference-to-output consistency. We empirically find that
$\Delta=10$ provides a suitable balance.

\subsection{Dual-Teacher On-Policy Distillation}
We observe that multi-image SFT enables joint modeling but shifts the model away from its high-quality single-image distribution, degrading its foundational generation capabilities.
Rather than further scaling the SFT stage, we introduce a targeted on-policy distillation (OPD) stage to correct this distribution shift.
Specifically, we employ two complementary teachers: a frozen base
teacher that preserves the base single-image generation prior and a multi-image teacher that provides cross-image consistency
supervision. The student $\theta$ and multi-image teacher
$\theta_{\mathrm{M}}$ are initialized from the SFT model, while the base
teacher $\theta_{\mathrm{B}}$ retains the pretrained parameters.

The student generates on-policy denoising trajectories.
At each denoising step, both teachers evaluate the same
student-generated joint state
$\mathbf{z}_\sigma =
\operatorname{Concat}_{i=1}^{N}(\mathbf{z}_{\sigma,i})$.
The base teacher processes each noisy latent independently
and concatenates its per-image predictions, whereas the
multi-image teacher jointly processes the entire set:
\begin{equation}
\begin{aligned}
    v_{\mathrm{B}}^\sigma
    &=
    \operatorname{Concat}_{i=1}^{N}
    \left[f_{\theta_{\mathrm{B}}}
    (\mathbf{z}_{\sigma,i}, \sigma)\right], \\
    v_{\mathrm{M}}^\sigma
    &=
    f_{\theta_{\mathrm{M}}}(\mathbf{z}_\sigma, \sigma).
\end{aligned}
\label{eq:teacher_predictions}
\end{equation}
Writing the student's joint velocity prediction as
$v_\theta^\sigma = f_\theta(\mathbf{z}_\sigma, \sigma)$,
we train the student by minimizing
\begin{equation}
    \mathbb{E}_{\mathbf{z}_\sigma \sim \tau_\theta}
    \left[
        \sum_{k \in \{\mathrm{B}, \mathrm{M}\}}
        \lambda_k(\sigma)
        \left\|v_\theta^\sigma - v_k^\sigma\right\|_2^2
    \right].
    \label{eq:dual_teacher_opd}
\end{equation}
where $\tau_\theta$ denotes the student rollout distribution
and $\lambda_k(\sigma)$ controls each teacher's contribution
at noise level $\sigma$.
This objective balances the base generation prior with
multi-image consistency supervision.

% The student generates on-policy denoising trajectories. At each
% denoising step, both teachers evaluate the same student-generated
% state $\mathbf{z}_\sigma$.The single-image base teacher processes each noisy latent separately, and its per-image velocity predictions are concatenated to form the joint velocity prediction. Let $v_\theta^\sigma$,
% $v_{\mathrm{B}}^\sigma$, and $v_{\mathrm{M}}^\sigma$ denote the
% velocity predictions of the student, base teacher, and multi-image
% teacher, respectively. We define
% \begin{equation}
%     \ell_k^\sigma
%     =
%     \left\|v_\theta^\sigma-v_k^\sigma\right\|_2^2,
%     \qquad k\in\{\mathrm{B},\mathrm{M}\},
%     \label{eq:teacher_matching}
% \end{equation}
% and optimize the weighted dual-teacher objective
% \begin{equation}
%     \mathcal{L}_{\mathrm{dual}}
%     =
%     \mathbb{E}_{\mathbf{z}_\sigma\sim\tau_\theta}
%     \left[
%         \lambda_{\mathrm{B}}(\sigma)\ell_{\mathrm{B}}^\sigma
%         +
%         \lambda_{\mathrm{M}}(\sigma)\ell_{\mathrm{M}}^\sigma
%     \right],
%     \label{eq:dual_teacher_opd}
% \end{equation}
% where $\tau_\theta$ denotes the student rollout distribution. The
% student thus receives two complementary supervision signals at every
% step, balancing the base generation prior with the multi-image consistency learned through SFT.

\noindent\textbf{Adaptive Multi-Image Teacher.}
Keeping the multi-image teacher fixed at the
SFT model would constrain the student to the initial
shifted SFT distribution. We instead update the multi-image teacher
as an exponential moving average of the student after each
optimization step:
\begin{equation}
    \theta_{\mathrm{M}}
    \leftarrow
    \mu\theta_{\mathrm{M}}+(1-\mu)\theta,
    \label{eq:ema_teacher}
\end{equation}
where $\mu$ is the momentum coefficient. The slowly evolving teacher
provides stable multi-image supervision while allowing its
distribution to improve together with the student. The base teacher
remains frozen throughout training.

\noindent\textbf{Noise-Dependent Teacher Weighting.}
We find that structural consistency across outputs is primarily established at high noise levels, whereas fine-grained fidelity to the reference benefits more from supervision at medium-to-low noise levels~\cite{zhong2024diffusion}.  
We therefore assign the multi-image teacher different weights at the two ends of
the noise range and use a simple linear interpolation in between:
\begin{equation}
\begin{aligned}
    \lambda_{\mathrm{M}}(\sigma)
    &= (1-\sigma)\alpha_{\mathrm{L}}
       +\sigma\alpha_{\mathrm{H}}, \\
    \lambda_{\mathrm{B}}(\sigma)
    &= 1-\lambda_{\mathrm{M}}(\sigma),
\end{aligned}
\label{eq:noise_weighting}
\end{equation}
where $\alpha_{\mathrm{L}}$ and $\alpha_{\mathrm{H}}$ are the
multi-image teacher weights at the lowest and highest noise levels,
respectively, with $\alpha_{\mathrm{H}}>\alpha_{\mathrm{L}}$. This
linear schedule places greater emphasis on multi-image consistency at
high noise and gradually increases the relative contribution of the
base teacher toward low noise.

\section{Experimental Results}
\label{sec:experiments}

% We organize the experiments around four questions:
% (i) can joint generation improve cross-image consistency while retaining
% reference fidelity, image quality, and prompt adherence;
% (ii) can OPD recover capabilities degraded by SFT;
% (iii) does the post-training recipe transfer across base models; and
% (iv) which SFT and OPD components account for the observed changes?
% The following is an experimental framework; numerical results and
% conclusions will be added after the evaluation protocol is finalized.
\begin{figure*}[!t]
    \centering
    \includegraphics[width=\textwidth]{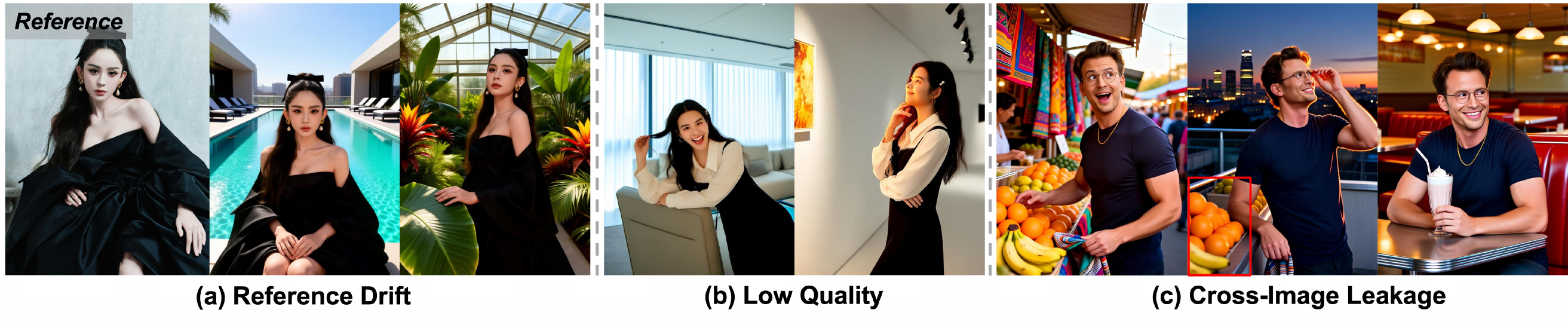}
    \vspace{-1.5em}
    \caption{Failure cases of multi-image SFT. Direct SFT can shift the generation distribution and compromise the base model's capabilities, resulting in reduced reference fidelity, degraded image quality with visible artifacts, and unintended cross-image copying.}
    \label{fig:sft}
\end{figure*}
\subsection{Experiment Settings}
\label{sec:exp_setup}

\noindent\textbf{Implementation Details.}
We use Qwen-Image-Edit-2511~\cite{wu2025qwen} and Qwen-Image-2.1~\cite{qwen2026qwenimage21} as backbones. Both SFT and OPD are performed using LoRA~\cite{hu2021lora} with rank 64 and $\alpha=1$. We use AdamW~\cite{loshchilov2017decoupled} with a global batch size of 64 and a learning rate of $1\times10^{-4}$. The SFT stage is trained for 15K steps, with a reference-drop probability of 0.1 and a reference RoPE offset of 10. The OPD stage is trained for 500 steps using 10-step ODE rollouts and an EMA decay of 0.9. For noise-dependent weighting, the multi-image teacher weight is linearly interpolated from 0.2 at the lowest noise level to 0.8 at the highest noise level, while the base-teacher weight is set to its complement. 
During training, we follow the backbone's token-count-dependent dynamic timestep shift. Our training dataset comprises 120K multi-image groups covering human subjects and general objects, curated from internal data sources. Dataset construction and inference settings are detailed in Appendices~\ref*{sec:dataset} and~\ref*{sec:inference_setting}.
% For inference, we use 40 sampling steps, a timestep shift of 10, and a CFG~\cite{ho2022classifier} scale of 5, which perform best under our multi-image sampling setting.

% \noindent\textbf{Training Dataset.}
% We build a data pipeline to curate 120K multi-image groups from internal data sources. After basic image-quality assessment, deduplication, and filtering, we group dispersed images using identity metadata. We then employ Qwen3-VL-32B-Instruct~\cite{bai2025qwen3} to remove samples that are inconsistent with others in the same group, with an additional ArcFace-based~\cite{deng2019arcface} filter for groups containing human faces. For caption annotation, Qwen3-VL-32B-Instruct processes each reference--target pair separately, after which the resulting captions are merged into a group-level annotation. To clearly separate image-specific instructions, each sub-prompt is delimited by \texttt{<Image\_i>} and \texttt{</Image\_i>} tags in the final JSON representation.

\noindent\textbf{Baselines.}
We compare against DreamShot~\cite{huang2026dreamshot} and iMontage~\cite{Fu_2026_CVPR}, which build on pretrained video models, and StoryDiffusion~\cite{zhou2024storydiffusion}, which uses training-free consistent self-attention. We also include proprietary models Seedream-5.0-Pro~\cite{bytedance2026seedream50pro} and Nano-Banana-2~\cite{raisinghani2026nanobanana2}. 
For our two main experimental backbones, we further compare independent generation (Base) with sequential generation, where Base-Prev and Base-AllPrev use the immediately preceding output and all preceding outputs, respectively, as references for subsequent generation.
To control for the effect of training data, we compare variants trained on the same dataset under multi-image and single-image settings, denoted by the suffixes \textit{-Multi} and \textit{-Single}, respectively.

\noindent\textbf{Evaluation.}
We evaluate reference-person and reference-object generation on internal test sets disjoint from the training data, each containing 100 reference images. Each reference has three test cases requiring 2, 3, and 4 outputs, respectively. Gemini-3.1-Pro~\cite{google2026gemini31pro} generates test prompts with diverse viewpoints, scenes, poses, and expressions. 
We assess input--output consistency, output--output consistency, image quality, and text following using conventional metrics and LLM-as-a-judge evaluation. We use ArcFace~\cite{deng2019arcface} for facial identity consistency, the LAION aesthetic predictor~\cite{schuhmann2022laion} for image quality, and CLIP-T~\cite{radford2021learning} for text--image alignment. 
To assess issues specific to joint generation, we additionally measure cross-image leakage to detect unintended content transfer across outputs and face copying (FC) to identify duplicated facial content that can inflate consistency scores. 
For LLM-based evaluation, we use Gemini-3.1-Pro for face consistency due to its better performance on this task, and GPT-5.5~\cite{openai2026gpt55} for the remaining dimensions. Object evaluation results are reported in Table~\ref*{tab:exp_object} in the appendix. Finally, we evaluate multi-image story generation on ViStoryBench~\cite{zhuang2026vistorybench} in the single-reference setting, as our method supports only one reference character.

\subsection{Main Results}
\label{sec:exp_main}

\begin{table*}[!t]
    \centering
    % \caption{Quantitative results on the Human test set. I--O and O--O denote reference-to-output and output-to-output consistency, respectively. FC denotes face copying across outputs, and CI Leakage denotes cross-image leakage. \textit{-Prev} and \textit{-AllPrev} use the preceding output and all preceding outputs as references, respectively. \textit{-Multi} and \textit{-Single} denote multi-image and single-image training on the same data. Best results within each backbone group are in \textbf{bold}, excluding the diagnostic FC and CI Leakage columns.}

    \caption{Quantitative results on the Human test set. I--O/O--O: reference-to-output/output-to-output consistency; FC: face copying; CI Leakage: cross-image leakage. \textit{-Prev}/\textit{-AllPrev} use the preceding/all preceding outputs as references; \textit{-Multi}/\textit{-Single} denote multi-/single-image training on the same data. Best results per backbone group are in \textbf{bold}, excluding the diagnostic FC and CI Leakage columns.}
    
    \label{tab:exp_main}

    \footnotesize
    \setlength{\tabcolsep}{3pt}
    \renewcommand{\arraystretch}{1.12}

    % \begin{tabularx}{\textwidth}{
    %     @{}l
    %     YYY @{\hspace{8pt}}
    %     YY @{\hspace{8pt}}
    %     YY @{\hspace{8pt}}
    %     YY @{\hspace{8pt}}
    %     c@{}
    % }
    \begin{tabularx}{\textwidth}{
        @{}l
        YYY
        YY
        YY
        YY
        c@{}
    }
        \toprule

        \textbf{Model}
        & \multicolumn{3}{c}{\textbf{O--O Consistency}}
        & \multicolumn{2}{c}{\textbf{I--O Consistency}}
        & \multicolumn{2}{c}{\textbf{Image Quality}}
        & \multicolumn{2}{c}{\textbf{Text Alignment}}
        & \multicolumn{1}{c}{\textbf{CI Leakage}}
        \\

        \cmidrule(lr){2-4}
        \cmidrule(lr){5-6}
        \cmidrule(lr){7-8}
        \cmidrule(lr){9-10}
        \cmidrule(lr){11-11}

        & ArcFace\,$\uparrow$
        & VLM\,$\uparrow$
        & FC\,$\downarrow$
        & ArcFace\,$\uparrow$
        & VLM\,$\uparrow$
        & LAION\,$\uparrow$
        & VLM\,$\uparrow$
        & CLIP-T\,$\uparrow$
        & VLM\,$\uparrow$
        & VLM\,$\downarrow$
        \\

        \midrule

        \datasetrow{Proprietary models}

        Seedream-5.0-Pro~\cite{bytedance2026seedream50pro}
        & 0.6492 & 2.8576 & 0.107
        & 0.7111 & 2.7237
        & 6.1740 & 4.1689
        & 0.3458 & 4.8515
        & 0.000
        \\

        % GPT-Image-2.5
        % & 0.7867 & 2.9571 & --
        % & 0.7965 & 2.8735
        % & 6.0514 & 4.3182
        % & 0.3542 & 4.9235
        % & 0.000
        % \\

        Nano-Banana-2~\cite{raisinghani2026nanobanana2}
        & 0.6861 & 2.8706 & 0.083
        & 0.6968 & 2.8552
        & 6.2275 & 4.2058
        & 0.3467 & 4.6510
        & 0.000
        \\

        \midrule

        \datasetrow{Open-source models}

        DreamShot~\cite{huang2026dreamshot}
        & 0.7073 & 2.7450 & 0.117
        & 0.4720 & 1.1533
        & 5.7717 & 3.9744
        & 0.3434 & 4.3158
        & 0.116
        \\

        % DreamShot-30Step
        % & 0.4476 & & --
        % & 0.3054 &
        % & 5.7347 &
        % & 0.3372 &
        % &
        % \\

        StoryDiffusion~\cite{zhou2024storydiffusion}
        & 0.7438 & 2.6170 & 0.287
        & 0.3009 & 0.4256
        & 5.6501 & 3.7853
        & 0.3414 & 2.9788
        & 0.086
        \\

        iMontage~\cite{Fu_2026_CVPR}
        & 0.6704 & 2.9222 & 0.334
        & 0.4806 & 1.7392
        & 5.9740 & 4.0522
        & 0.3141 & 3.1217
        & 0.874
        \\

        \midrule

        % -------------------------------------------------
        % Qwen-Image-Edit-2511: Human
        % -------------------------------------------------
        \datasetrow{Base: Qwen-Image-Edit-2511}

        Base
        & 0.4979 & 2.3078 & 0.091
        & 0.5886 & 2.0783
        & 6.0017 & 3.9566
        & 0.3556 & \textbf{4.7874}
        & 0.000
        \\

        Base-Prev
        & 0.5761 & 2.4187 & 0.104
        & 0.6025 & 2.0689
        & \textbf{6.0057} & \textbf{3.9633}
        & \textbf{0.3578} & 4.7836
        & 0.001
        \\

        Base-AllPrev
        & 0.5954 & 2.4487 & 0.128
        & 0.6085 & 2.0749
        & 5.9753 & 3.9478
        & 0.3571 & 4.7229
        & 0.010
        \\

        SFT-Single
        & 0.5269 & 2.2643 & 0.086
        & 0.6078 & 1.9361
        & 5.8961 & 3.9310
        & 0.3552 & 4.7870
        & 0.000
        \\

        SFT-Multi
        & 0.5478 & 2.3455 & 0.087
        & 0.5668 & 1.8316
        & 5.7528 & 3.7878
        & 0.3490 & 4.6020
        & 0.094
        \\

        \rowcolor{oursblue}
        \textbf{OPD (Ours)}
        & \textbf{0.6013} & \textbf{2.4673} & 0.114
        & \textbf{0.6446} & \textbf{2.1713}
        & 5.9943 & 3.9167
        & 0.3525 & 4.7559
        & 0.038
        \\

        % \midrule

        % -------------------------------------------------
        % Qwen-Image-Edit-2511: Object
        % -------------------------------------------------
        % \modelsetrow{Qwen-Image-Edit-2511}{Object}

        % Base
        % & N/A & 2.8837 & --
        % & N/A & 2.9233
        % & 5.4512 & 3.9889
        % & 0.3254 & 4.2074
        % & 0.0181
        % \\

        % SFT-S
        % & N/A & 2.8627 & --
        % & N/A & 2.8953
        % & 5.3963 & 3.9644
        % & 0.3244 & 3.9989
        % & 0.1156
        % \\

        % SFT
        % & N/A & \texttt{--} & --
        % & N/A & \texttt{--}
        % & 5.3124 & \texttt{--}
        % & 0.3223 & \texttt{--}
        % & \texttt{--}
        % \\

        % OPD
        % & N/A & \texttt{--} & --
        % & N/A & \texttt{--}
        % & 5.4631 & \texttt{--}
        % & 0.3241 & \texttt{--}
        % & \texttt{--}
        % \\

        \midrule

        % -------------------------------------------------
        % Qwen-Image-2.1: Human
        % -------------------------------------------------
        \datasetrow{Base: Qwen-Image-2.1}

        Base
        & 0.6550 & 2.7450 & 0.168
        & 0.7337 & 2.7508
        & 5.8164 & 4.0812
        & 0.3568 & 4.8701
        & 0.000
        \\

        Base-Prev
        & 0.6793 & 2.8180 & 0.189
        & 0.7260 & 2.6900
        & 5.8793 & 4.0789
        & 0.3558 & \textbf{4.8827}
        & 0.001
        \\

        Base-AllPrev
        & 0.6878 & 2.8280 & 0.197
        & 0.7290 & 2.7052
        & 5.8714 & 4.0589
        & 0.3556 & 4.8343
        & 0.004
        \\

        SFT-Single
        & 0.5120 & 2.2399 & 0.065
        & 0.5822 & 2.0721
        & 5.6679 & 3.8900
        & 0.3526 & 4.8025
        & 0.000
        \\

        SFT-Multi
        & 0.6856 & 2.7232 & 0.099
        & 0.6738 & 2.3586
        & 5.7681 & 3.8944
        & 0.3465 & 4.6581
        & 0.002
        \\

        OPD-Single
        & 0.6589 & 2.7508 & 0.156
        & 0.7348 & 2.7067
        & 5.8067 & 4.0744
        & \textbf{0.3575} & 4.8677
        & 0.000
        \\

        \rowcolor{oursblue}
        \textbf{OPD (Ours)}
        & \textbf{0.7275} & \textbf{2.8660} & 0.151
        & \textbf{0.7535} & \textbf{2.8211}
        & \textbf{5.8994} & \textbf{4.1122}
        & 0.3544 & 4.8089
        & 0.000
        \\

        % \midrule

        % -------------------------------------------------
        % Qwen-Image-2.1: Object
        % -------------------------------------------------
        % \modelsetrow{Qwen-Image-2.1}{Object}

        % Base
        % & N/A & \texttt{--} & --
        % & N/A & \texttt{--}
        % & 5.3402 & \texttt{--}
        % & 0.3274 & \texttt{--}
        % & \texttt{--}
        % \\

        % SFT-S
        % & N/A & \texttt{--} & --
        % & N/A & \texttt{--}
        % & 5.2568 & \texttt{--}
        % & 0.3256 & \texttt{--}
        % & \texttt{--}
        % \\

        % SFT
        % & N/A & \texttt{--} & --
        % & N/A & \texttt{--}
        % & 5.3087 & \texttt{--}
        % & 0.3246 & \texttt{--}
        % & \texttt{--}
        % \\

        % OPD-S
        % & N/A & \texttt{--} & --
        % & N/A & \texttt{--}
        % & 5.3394 & \texttt{--}
        % & 0.3273 & \texttt{--}
        % & \texttt{--}
        % \\

        % OPD
        % & N/A & \texttt{--} & --
        % & N/A & \texttt{--}
        % & 5.4031 & \texttt{--}
        % & 0.3283 & \texttt{--}
        % & \texttt{--}
        % \\

        \bottomrule
    \end{tabularx}
\end{table*}

\noindent\textbf{SFT Analysis.}
Table~\ref{tab:exp_main} shows that multi-image SFT improves output-to-output consistency over the base models but degrades reference fidelity, image quality, and text alignment, suggesting a distribution shift that compromises pretrained capabilities.
Figure~\ref{fig:sft} further illustrates the reduced reference fidelity and image quality, along with unintended cross-image leakage.
In Figure~\ref{fig:sft}(c), the second output incorrectly copies the fruit-stall background from the first, although this background is unrelated to its prompt.

\noindent\textbf{OPD Analysis.}
To correct the distribution shift introduced by multi-image SFT, we apply dual-teacher OPD. Table~\ref{tab:exp_main} shows that OPD further improves cross-output consistency and reduces cross-image leakage, while recovering reference fidelity, image quality, and text adherence to levels comparable to the base models. 
% These gains support OPD's effectiveness in mitigating SFT-induced distribution shift. 
Table~\ref{tab:vistorybench_main} also shows the effectiveness of our method on ViStoryBench. 
% Table~3 further shows that the OPD models retain the single-image generation capabilities.

\noindent\textbf{Comparisons.}
Base-Prev and Base-AllPrev improve consistency by reusing generated images as references, but remain slightly weaker overall than our method and incur higher latency due to sequential generation (Table~\ref*{tab:inference_efficiency} in the appendix). Our method also offers a better overall balance than video-based DreamShot and iMontage and training-free StoryDiffusion, particularly in reference fidelity. High FC scores further suggest that some methods' output consistency may be inflated by face copying. Finally, SFT--OPD enables Qwen-Image-2.1 to achieve competitive performance against the evaluated proprietary models.

\noindent\textbf{Why the student can outperform its teachers.}
Table~\ref{tab:exp_main} shows that the student after OPD surpasses both teacher baselines, Base and SFT-Multi, in O--O and I--O consistency. We attribute these gains to two factors. First, multi-image SFT already learns group consistency, but degradation in image quality and other foundational capabilities can introduce artifacts and deviations from the reference, lowering O--O consistency scores. Second, the OPD model jointly generates image groups, reducing variations inherent in independent denoising and limiting excessive deviations 
from the reference in individual outputs, thereby improving I--O consistency.

\noindent\textbf{Training Data Analysis.}
SFT-Single in Table~\ref{tab:exp_main} denotes models fine-tuned on the same data in a single-image setting. Its limited gains in cross-output consistency support the importance of joint multi-image training beyond the data's contribution. For the CFG-distilled Qwen-Image-2.1, single-image SFT causes substantial degradation, possibly due to an objective mismatch~\cite{he2026dc}. Applying OPD-Single restores performance to near the base-model level, highlighting its value for adapting distilled models~\cite{jiang2026d}.

\noindent\textbf{Qualitative Results.}
\begin{figure*}[!t]
    \centering
    \includegraphics[width=\textwidth]{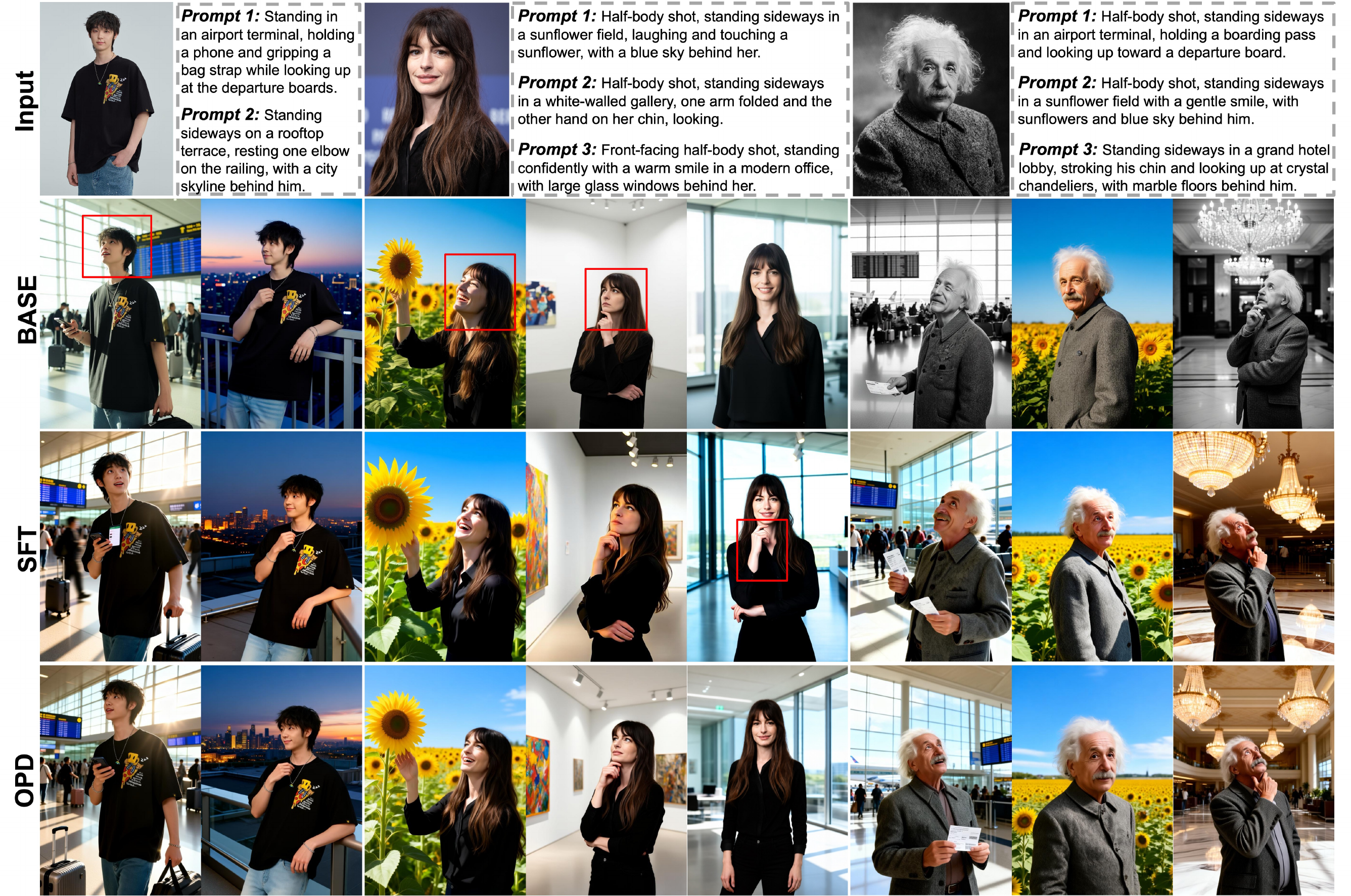}
    \vspace{-1.5em}
    \caption{Qualitative comparison. Our method improves cross-output identity consistency over the base model across expressions and poses, while preserving image quality through OPD. The rightmost example highlights the benefits of shared attention for style consistency.}
    \label{fig:main_vis}
\end{figure*}
Figure~\ref{fig:main_vis} compares the base, SFT, and OPD models. Although the base model produces high-quality images, independent stochastic denoising leads to noticeable appearance variation across outputs, with the rightmost example also showing inconsistent visual styles. The OPD model retains the cross-image consistency learned through joint attention during SFT while recovering image quality through supervision from the base teacher. 
% The resulting image groups exhibit stronger consistency in both subject appearance and visual style while maintaining high visual quality.

\begin{table}[!t]
    \centering
    \caption{Multi-image story generation results on ViStoryBench in the single-reference setting, as our method supports only one reference character. Our model is based on Qwen-Image-2.1.}
    \label{tab:vistorybench_main}

    \footnotesize
    \setlength{\tabcolsep}{2pt}
    \renewcommand{\arraystretch}{1.12}

    \begin{tabularx}{\columnwidth}{
        @{}l
        *{6}{>{\centering\arraybackslash}X}
        @{}
    }
        \toprule

        \textbf{Model}
        & \multicolumn{2}{c}{\makebox[0pt]{\textbf{CIDS (Face)}}}
        & \multicolumn{2}{c}{\makebox[0pt]{\textbf{CSD (Style)}}}
        & \textbf{AES}
        & \textbf{Prompt}
        \\

        \cmidrule(lr){2-3}
        \cmidrule(lr){4-5}

        & O-O\,$\uparrow$
        & I-O\,$\uparrow$
        & O-O\,$\uparrow$
        & I-O\,$\uparrow$
        & Score\,$\uparrow$
        & Score\,$\uparrow$
        \\

        \midrule

        DreamShot
        & 62.5 & 60.2 & \textbf{61.5} & 46.8 & \textbf{5.42} & \underline{2.89} \\

        Base
        & 65.5 & \textbf{74.7} & 50.0 & \underline{58.1} & 5.32 & \textbf{2.91} \\

        SFT
        & \underline{66.0} & 64.1 & 55.2 & 49.6 & 4.82 & 2.50 \\

        OPD
        & \textbf{69.1} & \underline{73.9} & \underline{57.2} & \textbf{59.9} & \underline{5.36} & 2.87 \\

        \bottomrule
    \end{tabularx}
    \vspace{-1em}
\end{table}

\subsection{Ablation Studies}
\label{sec:exp_ablations}
% =========================================================
% Required in the preamble (if not already defined)
% =========================================================
% \usepackage{booktabs}
% \usepackage{tabularx}
% \newcolumntype{Y}{>{\centering\arraybackslash}X}

% =========================================================
% Ablation table
% =========================================================
\begin{table*}[!t]
    \centering
    \caption{Ablation study on the Human test set with Qwen-Image-Edit-2511 as the backbone. \textit{Fixed 0.5} uses equal teacher weights across all noise levels. \textit{One/Step} selects one of the two teachers uniformly at random at each rollout step. \textit{Base Only} removes multi-image teacher supervision, and \textit{Base Init} initializes the student from the base model.}
    % \caption{Ablation study on the Human test set with Qwen-Image-Edit-2511 as the backbone. ``Fixed 0.5'' uses equal teacher weights across all noise levels. ``One/Step'' selects one of the two teachers uniformly at random at each rollout step. ``Base Only'' removes multi-image teacher supervision, and ``Base Init'' initializes the student from the base model.}
    \label{tab:ablation}

    \footnotesize
    \setlength{\tabcolsep}{3pt}
    \renewcommand{\arraystretch}{1.12}

    % \begin{tabularx}{\textwidth}{
    %     @{}l
    %     YY @{\hspace{8pt}}
    %     YY @{\hspace{8pt}}
    %     YY @{\hspace{8pt}}
    %     YY @{\hspace{8pt}}
    %     c@{}
    % }

    \begin{tabularx}{\textwidth}{
            @{}l
            YY
            YY
            YY
            YY
            c@{}
        }
        \toprule

        \textbf{Method}
        & \multicolumn{2}{c}{\textbf{O--O Consistency}}
        & \multicolumn{2}{c}{\textbf{I--O Consistency}}
        & \multicolumn{2}{c}{\textbf{Image Quality}}
        & \multicolumn{2}{c}{\textbf{Text Alignment}}
        & \multicolumn{1}{c}{\textbf{CI Leakage}}
        \\

        \cmidrule(lr){2-3}
        \cmidrule(lr){4-5}
        \cmidrule(lr){6-7}
        \cmidrule(lr){8-9}
        \cmidrule(lr){10-10}

        & ArcFace\,$\uparrow$
        & VLM\,$\uparrow$
        & ArcFace\,$\uparrow$
        & VLM\,$\uparrow$
        & LAION\,$\uparrow$
        & VLM\,$\uparrow$
        & CLIP-T\,$\uparrow$
        & VLM\,$\uparrow$
        & VLM\,$\downarrow$
        \\

        \midrule

        SFT w/o Ref Drop
        & 0.5309 & 2.2423
        & 0.5641 & 1.7914
        & \textbf{5.7802} & 3.7620
        & 0.3481 & 4.5563
        & 0.107
        \\

        % SFT w/o Ref Drop 00_00  - 0.5255 - 0.6029

        SFT w/o Mask
        & \textbf{0.5878} & \textbf{2.5147}
        & 0.5090 & 1.6338
        & 5.6661 & 3.7230
        & 0.3360 & 4.0963
        & 0.351
        \\

        % SFT RoPE Offset $=1$
        % & 0.5397 & 2.2861
        % & 0.5613 & \underline{1.8254}
        % & \underline{5.7713} & \underline{3.7853}
        % & \textbf{0.3503} & \underline{4.6152}
        % & --
        % \\

        % SFT RoPE Offset $=100$
        % & 0.5279 & 2.2369
        % & 0.5239 & 1.6933
        % & 5.7677 & 3.7798
        % & \underline{0.3494} & \textbf{4.6256}
        % & --
        % \\

        \rowcolor{oursblue}
        \textbf{SFT}
        & 0.5478 & 2.3455
        & \textbf{0.5668} & \textbf{1.8316}
        & 5.7528 & \textbf{3.7878}
        & \textbf{0.3490} & \textbf{4.6020}
        & \textbf{0.094}
        \\

        \midrule

        OPD w/o Mask
        & \textbf{0.6073} & \textbf{2.4765}
        & 0.6221 & 2.0022
        & 5.8608 & 3.8567
        & 0.3498 & 4.6047
        & 0.063
        \\

        % OPD RoPE Offset $=1$
        % & 0.5513 & 2.2462
        % & 0.6074 & 2.0381
        % & \underline{5.9674} & \textbf{3.9178}
        % & \textbf{0.3530} & 4.6112
        % & --
        % \\

        % OPD RoPE Offset $=100$
        % & 0.5697 & 2.4496
        % & 0.5681 & 1.8166
        % & \textbf{5.9792} & 3.8843
        % & 0.3515 & 3.5911
        % & --
        % \\

        OPD w/o EMA
        & 0.5793 & 2.3300
        & 0.6128 & 1.9955
        & 5.7529 & 3.8133
        & 0.3502 & \underline{4.6730}
        & \underline{0.049}
        \\

        OPD Fixed 0.5
        & 0.5894 & 2.4299
        & \underline{0.6295} & \underline{2.1685}
        & 5.9395 & 3.8822
        & \underline{0.3510} & 4.4538
        & 0.059
        \\

        OPD One/Step
        & 0.5871 & 2.4277
        & 0.6238 & 2.1657
        & \textbf{6.0021} & \underline{3.9066}
        & 0.3507 & 4.5526
        & 0.072
        \\

        OPD Base Only
        & 0.5638 & 2.3943
        & 0.6007 & 2.0443
        & 5.9720 & 3.8900
        & 0.3504 & 4.4559
        & 0.055
        \\

        OPD Base Init
        & 0.1947 & 0.7413
        & 0.1586 & 0.3812
        & 4.8087 & 2.3352
        & 0.3219 & 3.7292
        & 0.182
        \\

        \rowcolor{oursblue}
        \textbf{OPD}
        & \underline{0.6013} & \underline{2.4673}
        & \textbf{0.6446} & \textbf{2.1713}
        & \underline{5.9943} & \textbf{3.9167}
        & \textbf{0.3525} & \textbf{4.7559}
        & \textbf{0.038}
        \\

        \bottomrule
    \end{tabularx}
\end{table*}
\begin{figure}[!t]
    \centering
    \includegraphics[width=\linewidth]{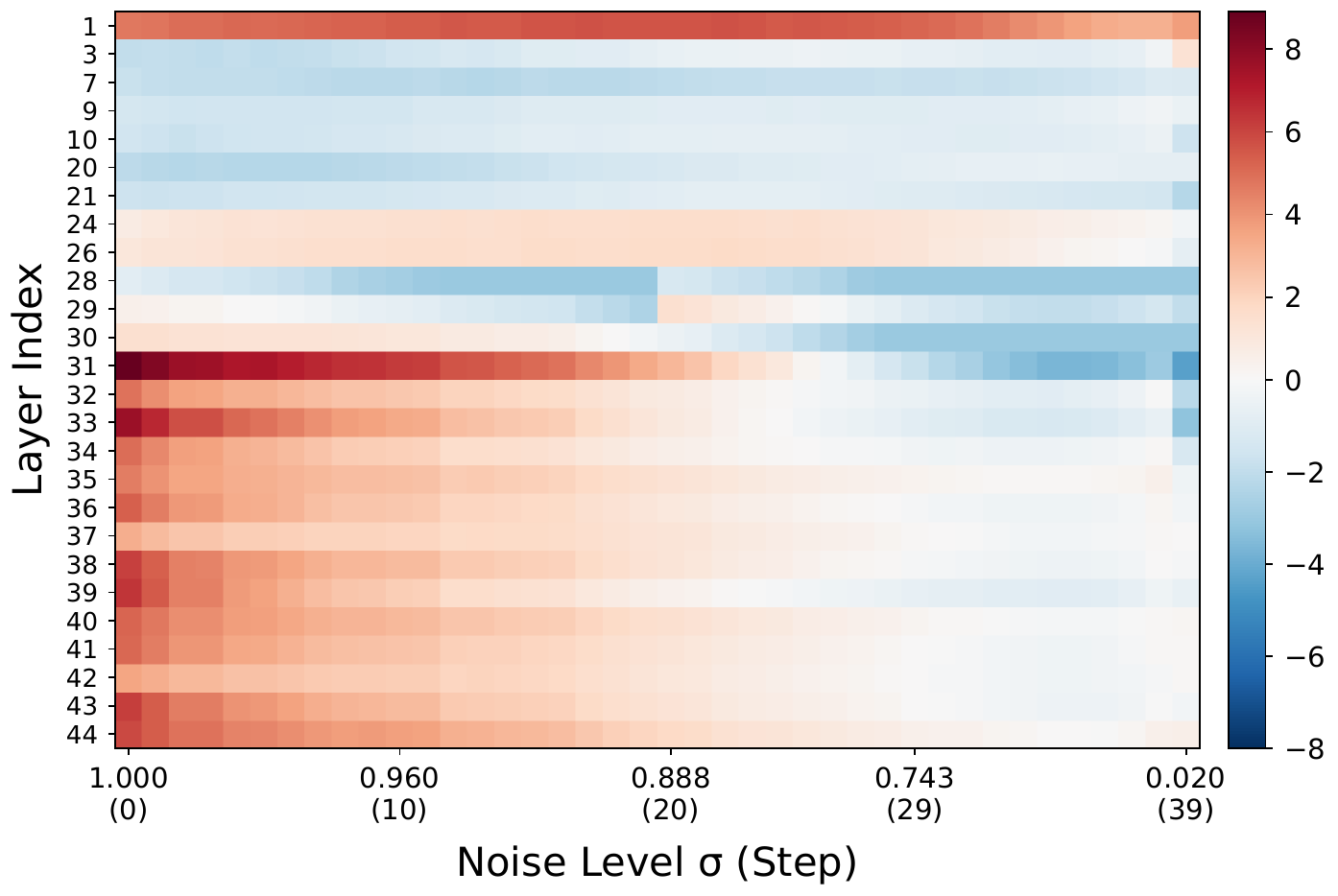}
    \vspace{-1.0em}

    \caption{
Differences in cross-output attention mass from output-image queries to key tokens of other noisy output images (\textit{w/ Ref Drop} $-$ \textit{w/o Ref Drop}, in percentage points).
Each entry corresponds to a specific noise level and layer, with values averaged over the full test set.
Selected layers from the first 45 layers are shown; omitted layers exhibit minor changes.
Reference dropping increases cross-output attention primarily at high noise levels.
}
% \vspace{-1.0em}
    \label{fig:attn}
\end{figure}

\noindent\textbf{SFT Components.}
Table~\ref{tab:ablation} evaluates design choices during SFT. Random reference-image dropping improves output consistency by encouraging the model to exchange subject information among noisy targets. To examine this effect, we compare cross-output attention mass between models trained with and without reference dropping across noise levels and layers. Figure~\ref{fig:attn} shows that reference dropping increases cross-output attention primarily at high noise levels, supporting this interpretation.
Removing the attention mask yields the highest output consistency but substantially increases cross-image leakage, with a copy score of 0.35. 
% Without the mask, each output can access prompts intended for other images, leading to instruction interference and unintended content transfer.
% The RoPE frame-offset ablation further highlights the importance of an appropriate positional separation between the reference and target images, which we analyze in more detail in Table 4.

\noindent\textbf{OPD Components.}
Table~\ref{tab:ablation} evaluates the components of OPD. 
Keeping the multi-image teacher fixed constrains refinement of the initial SFT distribution, resulting in lower image quality and consistency than EMA updates. 
Noise-dependent weighting improves the balance between consistency and image quality over equal weighting, emphasizing the multi-image teacher at high noise and the base teacher at low noise (Table~\ref*{tab:teacher2_weight_ablation} in the appendix).
Simultaneous weighted dual-teacher supervision outperforms randomly selecting a single teacher at each rollout step.
Using only the base teacher reduces output consistency, confirming the importance of continued multi-image supervision.
Finally, initializing from the base model instead of SFT leads to training collapse, highlighting the importance of SFT initialization.
% Noise-dependent weighting improves the balance between consistency and image quality over equal weighting, emphasizing the multi-image teacher at high noise and the base teacher at low noise (Table~6).
% Simultaneous dual-teacher supervision further outperforms randomly selecting one teacher at each rollout step, suggesting that combining their feedback more effectively exploits their complementary capabilities. 
% Using only the base teacher substantially reduces output consistency, confirming the importance of continued multi-image supervision. 
% Finally, initializing the student from the base model instead of the SFT model leads to training collapse, highlighting the need to establish multi-image generation capability before OPD.
% \begin{figure*}[!t]
%     \centering
%     \includegraphics[width=\textwidth]{figures/rope.pdf}
%     \vspace{-1.5em}
%     \caption{Rope}
%     \label{fig:method}
% \end{figure*}

\begin{figure}[!t]
    \centering
    \includegraphics[width=\columnwidth]{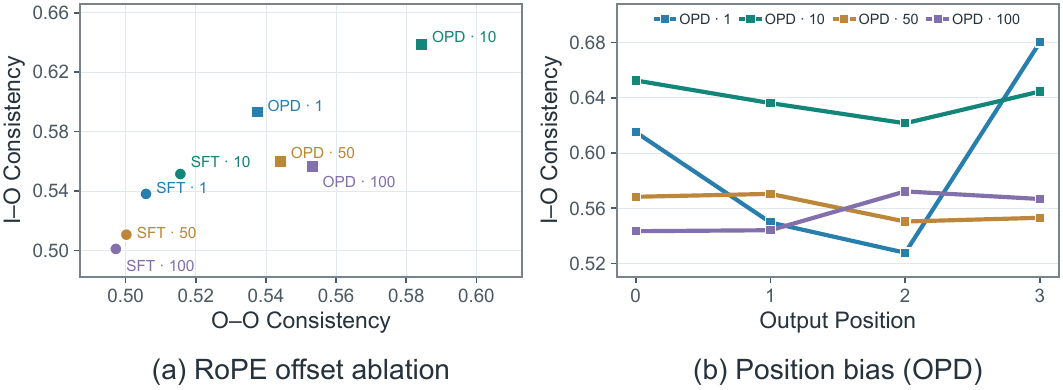}
    \vspace{-1.5em}
    \caption{
Reference RoPE offset ablation using Qwen-Image-Edit-2511.
(a) Overall I--O and O--O consistency.
(b) I--O consistency across output positions (Pos.).
All consistency scores are measured using ArcFace similarity.
Small offsets introduce positional bias, whereas large offsets reduce overall consistency.
}
    \label{fig:rope}
    \vspace{-1.0em}
\end{figure}

\noindent\textbf{Reference RoPE Offset Analysis.}
Figure~\ref{fig:rope} examines how the reference RoPE offset affects consistency.
We cyclically rotate the prompts of 100 four-output cases, yielding 400 cases with identical prompt coverage at each position.
Offset 1 follows Qwen-Image's default convention, placing the reference one frame after the last output.
For larger offsets, we use fixed reference-frame positions, as small distance variations have little effect when the reference is already sufficiently far from all outputs.
An offset of 1 places the reference one position beyond the last output, creating substantial relative differences in reference-to-output distances and introducing pronounced positional bias.
As shown in Figure~\ref{fig:rope}(b), I--O consistency varies markedly across output positions, with position~3, closest to the reference, performing best.
Offsets of 10 or greater reduce this bias, but 50 and 100 lower overall consistency, suggesting that excessive positional separation weakens reference conditioning.
We therefore choose an offset of 10 to balance positional uniformity and reference fidelity.

% =========================================================
% Single-column table
% =========================================================

\begin{table}[!t]
    \centering
    \caption{Reference-free text-to-multi-image generation on the Human test set. The results demonstrate that the learned cross-image consistency generalizes to text-only generation.}
    \label{tab:t2i}

    \footnotesize
    \setlength{\tabcolsep}{2pt}
    \renewcommand{\arraystretch}{1.12}

    \begin{tabularx}{\columnwidth}{
        @{}l
        *{2}{>{\centering\arraybackslash}X} @{\hspace{4pt}}
        *{2}{>{\centering\arraybackslash}X} @{\hspace{4pt}}
        *{2}{>{\centering\arraybackslash}X}
        @{}
    }
        \toprule

        \textbf{Model}
        & \multicolumn{2}{c}{%
            \shortstack{\textbf{O--O Consis}}%
        }
        & \multicolumn{2}{c}{%
            \shortstack{\textbf{Image Quality}}%
        }
        & \multicolumn{2}{c}{%
            \shortstack{\textbf{Text Alignment}}%
        }
        \\

        \cmidrule(lr){2-3}
        \cmidrule(lr){4-5}
        \cmidrule(lr){6-7}

        & ArcFace\,$\uparrow$
        & VLM\,$\uparrow$
        & LAION\,$\uparrow$
        & VLM\,$\uparrow$
        & CLIP-T\,$\uparrow$
        & VLM\,$\uparrow$
        \\

        \midrule

        % -------------------------------------------------
        % Qwen-Image-Edit-2511: Human
        % -------------------------------------------------
        % \compactmodelsetrow{Qwen-Image-Edit-2511}{Human}
 
        % Base & 0.2501 & & 6.0535 & & 0.3623 & \\
        % OPD  & & & & & & \\

        % \midrule

        % -------------------------------------------------
        % Qwen-Image-2.1: Human
        % -------------------------------------------------
        \compactdatasetrow{Base: Qwen-Image-2.1}

        Base & 0.2263 & 0.9118 & 5.5781 & 4.3400 & 0.3579 & 4.7665 \\
        Ours  & 0.3123 & 1.7788 & 5.7922 & 4.3478 & 0.3523 & 4.7220 \\

        \bottomrule
    \end{tabularx}
\end{table}

\noindent\textbf{Consistency Transfer to Text-to-Image Generation.}
We evaluate reference-free generation on the Human test set.
Table~\ref{tab:t2i} shows improved cross-output consistency over the base model in text-only generation, suggesting that the learned consistency transfers to other tasks.
Image quality and text alignment remain comparable to the base model.

\section{Conclusion and Limitations}
We introduced an SFT--OPD framework for adapting pretrained image generators to joint multi-image generation.
We first perform SFT on high-quality image groups to learn cross-image dependencies through joint attention.
Reference-image dropping encourages information exchange among noisy outputs, while an appropriate reference RoPE offset balances positional uniformity and reference fidelity.
Dual-teacher OPD then mitigates SFT-induced degradation in pretrained capabilities.
It combines the base model's high-quality generation prior with the group consistency of an evolving multi-image teacher initialized from SFT, using noise-dependent supervision on student-generated trajectories.
Experiments show that SFT establishes cross-output consistency, while OPD largely restores pretrained capabilities.
These findings suggest that SFT--OPD offers a promising approach to acquiring downstream task capabilities while preserving pretrained strengths.
Future work will explore efficient scaling to larger image sets and general-purpose multi-image generation models, with further details in Appendix~\ref*{sec:limitation}.

% \section*{LLM Usage Statement}
% We used ChatGPT (OpenAI) to assist with language editing and polishing, including improvements to wording, grammar, and clarity. Qwen3-VL-32B-Instruct was used for data filtering and captioning, Gemini 3.1 Pro for test-prompt generation and face-consistency evaluation, and GPT-5.5 for other evaluation dimensions, as detailed in the paper. The authors take full responsibility for the manuscript, experimental results, and scientific conclusions.

% 只收录主论文中引用的文献
% {
%     \small
%     \bibliographystyle{ieeenat_fullname}
%     \bibliography{main}
% }

{
    \small
    \bibliographystyle{ieeenat_fullname}
    \bibliography{main}
}

\clearpage
\maketitlesupplementary

\appendix

\section{Dataset Construction}
\label{sec:dataset}

\begin{figure*}[!t]
    \centering
    \includegraphics[width=\textwidth]{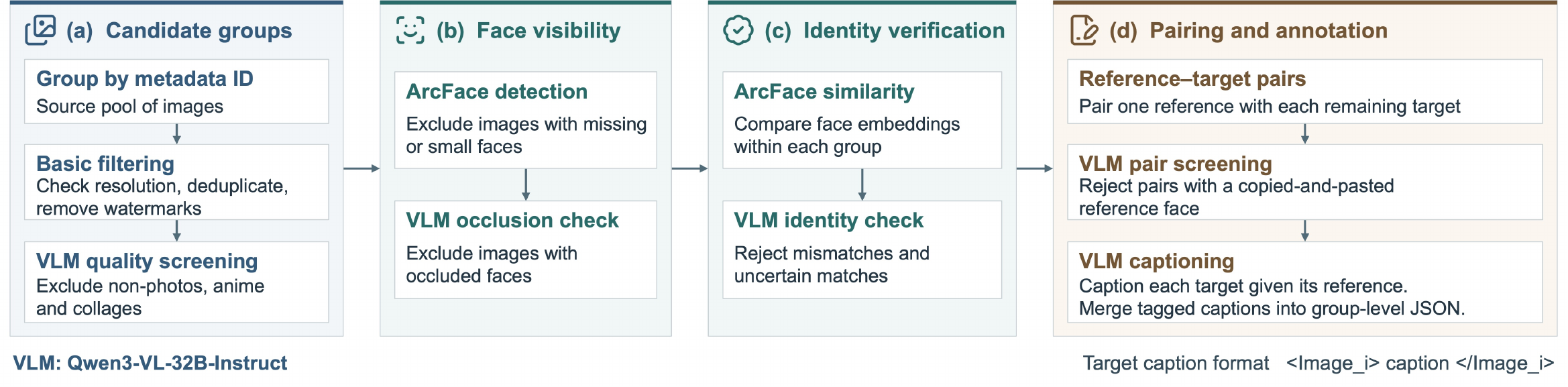}
    \vspace{-1.5em}
    \caption{Human data filtering and construction.}
    \label{fig:data}
\end{figure*}
\begin{table}[!hbp]
    \centering
    \caption{
        Training data distribution across 120K groups.
        Each entry reports the group count and percentage.
    }
    \label{tab:data_distribution}

    \footnotesize
    \setlength{\tabcolsep}{3pt}
    \renewcommand{\arraystretch}{1.12}

    \begin{tabularx}{\columnwidth}{@{}YYY@{}}
        \toprule
        \textbf{2 outputs}
        & \textbf{3 outputs}
        & \textbf{4 outputs} \\
        \midrule
        70,500 (58.75\%)
        & 31,546 (26.29\%)
        & 17,954 (14.96\%) \\
        \bottomrule
    \end{tabularx}
\end{table}
We describe the curation pipeline for human images, as other subject categories require only a subset of its steps. Table~\ref{tab:data_distribution} summarizes the training data distribution, and Figure~\ref{fig:data} illustrates the curation pipeline. We group images by the identity identifiers in their metadata and apply standard preprocessing, including resolution filtering, deduplication, and watermark removal. We use Qwen3-VL-32B-Instruct~\cite{bai2025qwen3} for all vision-language model (VLM) assessments and captioning. The VLM first screens for image quality and content, excluding, for example, anime-style illustrations and collages. The face detector in our ArcFace~\cite{deng2019arcface} pipeline then excludes images with no detectable face or with faces too small for reliable comparison. A subsequent VLM check removes images with occluded faces. To enforce identity consistency within each group, we filter candidate matches by ArcFace embedding similarity and use the VLM to verify the remaining matches. At both stages, we discard ambiguous matches to prioritize identity precision. Within each retained group, we designate one image as the reference and pair it with each target. The VLM rejects pairs that exhibit apparent copy-and-paste reuse of the reference face and generates a caption for each remaining target conditioned on its reference. Finally, we enclose the caption for target $i$ in \texttt{<Image\_i>} and \texttt{</Image\_i>} tags and combine the tagged captions into a single JSON annotation for the group.

\section{Inference Settings}
\label{sec:inference_setting}

We use 40 denoising steps and an output resolution of $672 \times 960$ pixels for all models. Table~\ref{tab:inference_settings} summarizes the classifier-free guidance (CFG)~\cite{ho2022classifier} scales and timestep-shift settings for the base, SFT, and OPD models. These settings account for differences between the two backbones and the effects of post-training on their sampling behavior.

\paragraph{Qwen-Image-Edit-2511.}
We set the CFG scale to 5 for all three variants, as we empirically find this value to work better for reference-conditioned generation. The base model retains its default resolution-dependent dynamic timestep shift. For the SFT and OPD models, we instead use a fixed timestep shift of 10 to account for the increased number of image tokens in joint multi-image generation. We find that the resulting shift toward higher noise levels improves the consistency of reference-subject attributes across jointly generated outputs. Applying the same fixed shift of 10 to the single-image base model did not improve consistency in our experiments, so we retain its default dynamic shift.

\paragraph{Qwen-Image-2.1.}
For this CFG-distilled backbone, we use the default CFG scale of 1 for the base model. Direct SFT perturbs the distilled sampling distribution, and we therefore use a CFG scale of 3 for the SFT model. Following OPD, which incorporates supervision from the original CFG-distilled base model, we return to a CFG scale of 1 for the final OPD model. All three variants retain the backbone's default resolution-dependent dynamic timestep shift.

% Single-column table.
% Preamble: \usepackage{booktabs,tabularx}
%           \usepackage[table]{xcolor}
\begin{table}[!t]
    \centering
    \caption{Inference settings. Dynamic denotes the backbone's default resolution-dependent timestep shift.}
    \label{tab:inference_settings}

    \footnotesize
    \setlength{\tabcolsep}{2pt}
    \renewcommand{\arraystretch}{1.12}

    \begin{tabularx}{\columnwidth}{
        @{}l
        *{3}{>{\centering\arraybackslash}X}
        @{}
    }
        \toprule
        \textbf{Model} & \textbf{CFG} & \textbf{Timestep shift} & \textbf{Steps} \\
        \midrule
        \rowcolor[gray]{0.93}
        \multicolumn{4}{c}{\textbf{\MakeUppercase{Base: Qwen-Image-Edit-2511}}} \\
        Base & 5.0 & Dynamic & 40 \\
        SFT  & 5.0 & 10      & 40 \\
        OPD  & 5.0 & 10      & 40 \\
        \midrule
        \rowcolor[gray]{0.93}
        \multicolumn{4}{c}{\textbf{\MakeUppercase{Base: Qwen-Image-2.1}}} \\
        Base & 1.0 & Dynamic & 40 \\
        SFT  & 3.0 & Dynamic & 40 \\
        OPD  & 1.0 & Dynamic & 40 \\
        \bottomrule
    \end{tabularx}
\end{table}

\begin{figure*}[!tb]
    \centering
    \includegraphics[width=\textwidth]{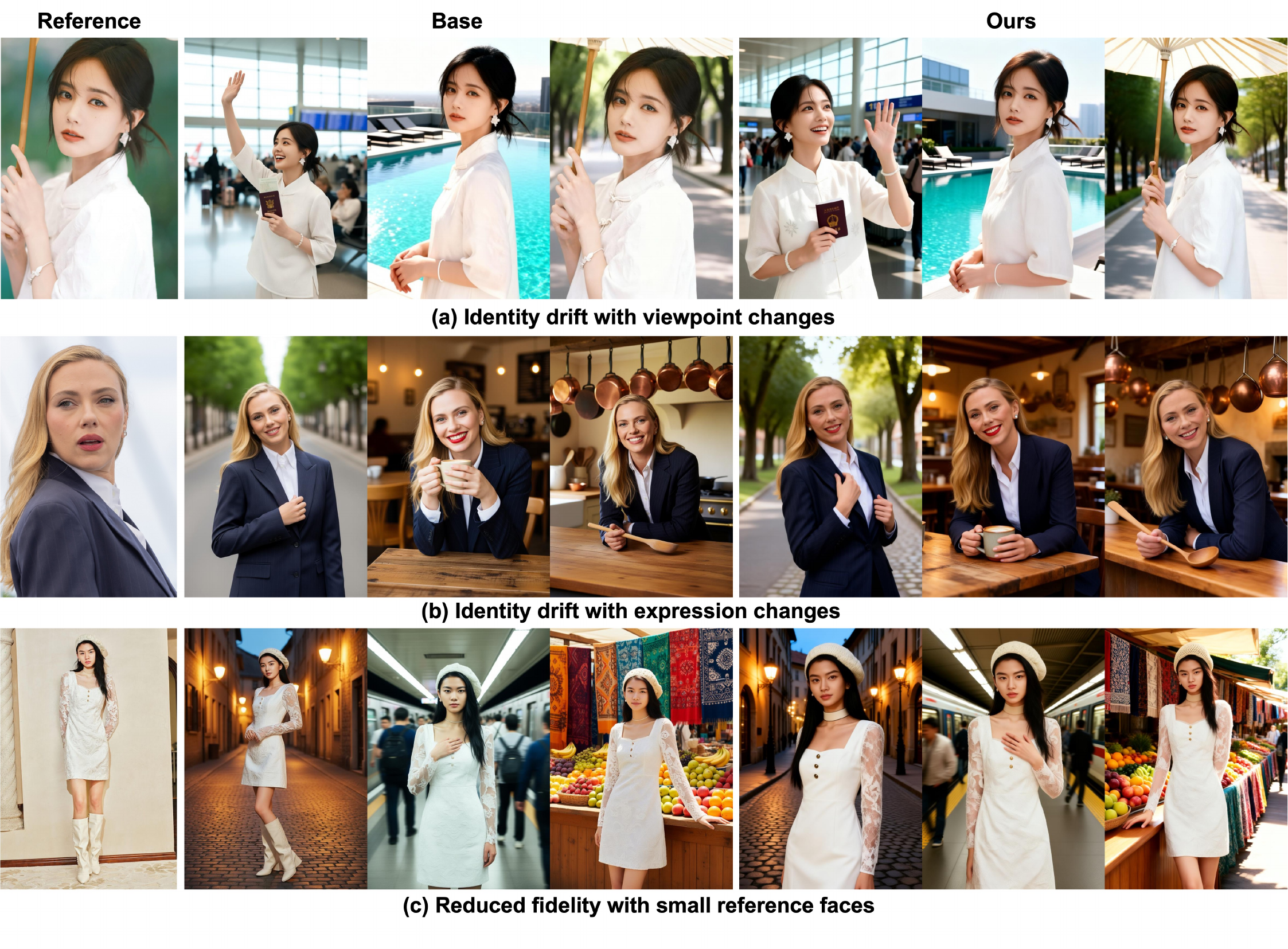}
    \vspace{-1.5em}
    \caption{Failure cases with Qwen-Image-Edit-2511. Our model relies on the base model's capabilities and still struggles with challenging inputs.}
    \label{fig:failure}
\end{figure*}

\section{Limitations}
\label{sec:limitation}

\paragraph{Dependence on Base-Model Capabilities.}
Our framework improves cross-output consistency through shared attention while preserving the base model's generation capabilities. Since enhancing these foundational capabilities is beyond our current focus, the resulting multi-image model remains constrained by the underlying backbone. As shown in Table~\ref*{tab:exp_main}, variants built on Qwen-Image-2.1~\cite{qwen2026qwenimage21} generally outperform their Qwen-Image-Edit-2511~\cite{wu2025qwen} counterparts, highlighting the influence of backbone quality. Figure~\ref{fig:failure} presents representative failure cases of Qwen-Image-Edit-2511, which still struggles with challenging inputs.
\paragraph{Efficient Scaling to Larger Image Sets.}
We currently focus on 2--4 outputs due to limited high-quality real-world group data and computational constraints. At a fixed per-image resolution, increasing the group size linearly expands the token sequence and quadratically increases dense attention computation, raising training and inference costs. Future work will curate larger image groups and explore efficient cross-image interaction through sparse attention~\cite{cai2026mixture,yang2026sparse,zhang2026spargeattention2}. Multi-image generation offers task-specific opportunities for sparsification. For example, when only subject identity is shared across outputs, cross-image attention could prioritize subject-relevant tokens while limiting interactions between unrelated backgrounds. Such selective information exchange may reduce computation and unintended background copying while preserving subject consistency.
\paragraph{Toward General Multi-Image Generation Models.}
Our current model focuses on reference-conditioned multi-image generation. Future work will extend a broader range of image generation and editing tasks to the multi-image setting, aiming for a unified model that accepts flexible numbers of input images and generates a variable number of outputs. We hypothesize that these tasks can benefit from shared representations and positive transfer, as they commonly require modeling cross-image relationships and maintaining consistency among outputs.

\section{Additional Analyses and Results}
\label{sec:add_result}
\begin{table*}[!t]
    \centering
    \caption{Quantitative results on the Object test set. I--O and O--O denote reference-to-output and output-to-output consistency, respectively. CI Leakage denotes cross-image leakage. Multi and Single denote multi-image and single-image training on the same data.}
    \label{tab:exp_object}

    \footnotesize
    \setlength{\tabcolsep}{3pt}
    \renewcommand{\arraystretch}{1.12}

    \begin{tabularx}{\textwidth}{@{}lYYYYYYc@{}}
        \toprule

        \textbf{Model}
        & \multicolumn{1}{c}{\textbf{O--O Consistency}}
        & \multicolumn{1}{c}{\textbf{I--O Consistency}}
        & \multicolumn{2}{c}{\textbf{Image Quality}}
        & \multicolumn{2}{c}{\textbf{Text Alignment}}
        & \multicolumn{1}{c}{\textbf{CI Leakage}}
        \\

        \cmidrule(lr){2-2}
        \cmidrule(lr){3-3}
        \cmidrule(lr){4-5}
        \cmidrule(lr){6-7}
        \cmidrule(lr){8-8}

        & VLM\,$\uparrow$
        & VLM\,$\uparrow$
        & LAION\,$\uparrow$
        & VLM\,$\uparrow$
        & CLIP-T\,$\uparrow$
        & VLM\,$\uparrow$
        & VLM\,$\downarrow$
        \\

        \midrule

        \rowcolor{datasetgray}
        \multicolumn{8}{c}{\textbf{\textsc{Base: Qwen-Image-Edit-2511}}}
        \\

        Base
        & 2.8837
        & \textbf{2.9233}
        & 5.4512 & 3.9889
        & \textbf{0.3254} & 4.2074
        & 0.018
        \\

        SFT-Single
        & 2.8627
        & 2.8729
        & 5.3963 & \textbf{4.0022}
        & 0.3244 & \textbf{4.2205}
        & \textbf{0.006}
        \\

        SFT-Multi
        & 2.8939
        & 2.8573
        & 5.3124 & 3.9789
        & 0.3223 & 4.0509
        & 0.144
        \\

        \rowcolor{oursblue}
        \textbf{OPD (Ours)}
        & \textbf{2.9022}
        & 2.9207
        & \textbf{5.4631} & 3.9978
        & 0.3246 & 4.2011
        & 0.035
        \\

        % \midrule

        % \rowcolor{datasetgray}
        % \multicolumn{8}{c}{\textbf{\textsc{Base: Qwen-Image-2.1}}}
        % \\

        % Base
        % & --
        % & --
        % & 5.3402 & --
        % & 0.3274 & --
        % & --
        % \\

        % SFT-Single
        % & --
        % & --
        % & 5.2568 & --
        % & 0.3256 & --
        % & --
        % \\

        % SFT-Multi
        % & --
        % & --
        % & 5.3087 & --
        % & 0.3246 & --
        % & --
        % \\

        % OPD-Single
        % & --
        % & --
        % & 5.3394 & --
        % & 0.3273 & --
        % & --
        % \\

        % \rowcolor{oursblue}
        % \textbf{OPD (Ours)}
        % & --
        % & --
        % & 5.4031 & --
        % & 0.3283 & --
        % & --
        % \\

        \bottomrule
    \end{tabularx}
\end{table*}

\subsection{Training Cost}
\label{sec:training_cost}
% =========================================================
% Single-column training cost table
% =========================================================
\begin{table}[!t]
    \centering
    \caption{
    Training cost in GPU hours for the SFT (15K steps) and OPD (500 steps) stages on both backbones, using 8 GPUs.
}
    \label{tab:gpu_hours}

    \footnotesize
    \setlength{\tabcolsep}{3pt}
    \renewcommand{\arraystretch}{1.12}

    \begin{tabularx}{\columnwidth}{@{}l *{3}{Y}@{}}
        \toprule
        \textbf{Backbone}
        & \textbf{SFT}
        & \textbf{OPD}
        & \textbf{Total}
        \\
        \midrule
        Qwen-Image-Edit-2511 & 105.1 & 53.2 & 158.3 \\
        Qwen-Image-2.1       & 121.7 & 36.6 & 158.3 \\
        \bottomrule
    \end{tabularx}
\end{table}
Table~\ref{tab:gpu_hours} reports the training cost of each stage in GPU hours. For both Qwen-Image-Edit-2511 and Qwen-Image-2.1, the SFT stage is trained for 15K steps and the OPD stage for 500 steps.

\subsection{Object Generation}
Table~\ref{tab:exp_object} reports results using general objects as references. Consistent with the Human results, multi-image SFT learns cross-output consistency, while OPD realigns the model with the base model's distribution. The gains on objects are modest, possibly because maintaining object consistency in this benchmark requires less fine-grained identity preservation than the more challenging Human task.

\subsection{Single-Image Capability Retention}
Table~\ref{tab:single} shows that our SFT--OPD models retain single-image generation capabilities across both backbones on the Human test set. Multi-image SFT degrades performance by shifting the model away from its pretrained distribution. With supervision from the base teacher, OPD restores performance to levels comparable to the base models.

\subsection{Inference Efficiency}
% 耗时/显存

% =========================================================
% Single-column table
% =========================================================

\begin{table}[!t]
    \centering
    \caption{Quantitative results for single-image generation on the Human test set. The multi-image OPD models retain the single-image generation capabilities of their base models.}
    \label{tab:single}

    \footnotesize
    \setlength{\tabcolsep}{2pt}
    \renewcommand{\arraystretch}{1.12}

    \begin{tabularx}{\columnwidth}{
    @{}l
    *{2}{>{\centering\arraybackslash}X} @{\hspace{4pt}}
    *{2}{>{\centering\arraybackslash}X} @{\hspace{4pt}}
    *{2}{>{\centering\arraybackslash}X}
    @{}
}
        \toprule

        \textbf{Model}
        & \multicolumn{2}{c}{%
            \shortstack{\textbf{I--O Consis}}%
        }
        & \multicolumn{2}{c}{%
            \shortstack{\textbf{Image Quality}}%
        }
        & \multicolumn{2}{c}{%
            \shortstack{\textbf{Text Alignment}}%
        }
        \\

        \cmidrule(lr){2-3}
        \cmidrule(lr){4-5}
        \cmidrule(lr){6-7}

        & ArcFace\,$\uparrow$
        & VLM\,$\uparrow$
        & LAION\,$\uparrow$
        & VLM\,$\uparrow$
        & CLIP-T\,$\uparrow$
        & VLM\,$\uparrow$
        \\

        \midrule

        % -------------------------------------------------
        % Qwen-Image-Edit-2511: Human
        % -------------------------------------------------
        \compactdatasetrow{Base: Qwen-Image-Edit-2511}

        Base
        & 0.5886 & 2.0783
        & 6.0017 & 3.9566
        & 0.3556 & 4.7874
        \\

        SFT
        & 0.5474 & 1.6573
        & 5.7391 & 3.8567
        & 0.3525 & 4.8318
        \\

        OPD
        & 0.6120 & 2.0638
        & 5.9667 & 3.9422
        & 0.3542 & 4.7994
        \\

        \midrule

        % -------------------------------------------------
        % Qwen-Image-Edit-2511: Object
        % -------------------------------------------------
        \compactdatasetrow{Base: Qwen-Image-2.1}

        Base
        & 0.7337 & 2.7508
        & 5.8164 & 4.0812
        & 0.3568 & 4.8701
        \\

        SFT
        & 0.6155 & 2.3013
        & 5.6597 & 3.9144
        & 0.3504 & 4.7254
        \\

        OPD
        & 0.7464 & 2.7596
        & 5.8269 & 3.9911
        & 0.3566 & 4.8136
        \\

        \bottomrule
    \end{tabularx}
\end{table}
\begin{table}[!t]
    \centering
    \caption{Inference time and GPU memory usage for different output group sizes using Qwen-Image-Edit-2511 on a single NVIDIA GPU. Since the base model generates one image at a time, its group generation time is measured by generating the images sequentially.}
    \label{tab:inference_efficiency}

    \footnotesize
    \setlength{\tabcolsep}{2pt}
    \renewcommand{\arraystretch}{1.12}

    \begin{tabularx}{\columnwidth}{
        @{}l
        *{2}{>{\centering\arraybackslash}X}
        @{}
    }
        \toprule
        \textbf{Model}
        & \textbf{Time (s)}
        & \textbf{Peak GPU memory (GiB)} \\
        \midrule
        \rowcolor[gray]{0.93}
        \multicolumn{3}{c}{\textbf{\MakeUppercase{Group size 2}}} \\
        Base & 34.296 & 55.088 \\
        Base-Prev & 45.701 & 55.095 \\
        Ours & 31.006 & 56.372 \\
        \midrule
        \rowcolor[gray]{0.93}
        \multicolumn{3}{c}{\textbf{\MakeUppercase{Group size 3}}} \\
        Base & 51.444 & 55.088 \\
        Base-Prev & 74.152 & 55.095 \\
        Base-AllPrev & 87.008 & 55.138 \\
        Ours & 43.338 & 57.660 \\
        \midrule
        \rowcolor[gray]{0.93}
        \multicolumn{3}{c}{\textbf{\MakeUppercase{Group size 4}}} \\
        Base & 68.592 & 55.088 \\
        Base-Prev & 102.603 & 55.095 \\
        Base-AllPrev & 144.364 & 55.464 \\
        Ours & 56.030 & 58.951 \\
        \bottomrule
    \end{tabularx}
\end{table}
Table~\ref{tab:inference_efficiency} compares inference time and GPU memory usage using Qwen-Image-Edit-2511 on a single NVIDIA GPU, with the base model generating each group sequentially. Although our implementation includes no optimizations specifically for multi-image generation, its runtime advantage grows with the output group size. The gains remain modest because longer token sequences increase the cost of dense attention.
To improve efficiency, we plan to investigate sparse attention for both training and inference~\cite{cai2026mixture,yang2026sparse,zhang2026spargeattention2}. Maintaining consistency across outputs may require only a subset of interactions between images, making selective attention to relevant tokens or blocks a natural fit for this task.

\subsection{Inference-Time Velocity Merging}
\label{sec:velocity_merge}
% =========================================================
% Single-column velocity-merge comparison table
% =========================================================
\begin{table}[!t]
    \centering
    \caption{
        Comparison with inference-time velocity merging on the Human test set using Qwen-Image-Edit-2511 as the backbone. \textit{SFT-Merge} combines the base and SFT velocity predictions at each denoising step using the same noise-dependent weights as OPD, without training. I--O and O--O are measured using ArcFace similarity.
    }
    \label{tab:velocity_merge}

    \footnotesize
    \setlength{\tabcolsep}{3pt}
    \renewcommand{\arraystretch}{1.12}

    \begin{tabularx}{\columnwidth}{@{}l *{4}{Y}@{}}
        \toprule
        \textbf{Method}
        & \textbf{I--O Consis}
        & \textbf{O--O Consis}
        & \textbf{LAION}
        & \textbf{CLIP-T}
        \\
        \midrule
        Base      & 0.5886 & 0.4979 & 6.0017 & 0.3556 \\
        SFT       & 0.5668 & 0.5478 & 5.7528 & 0.3490 \\
        SFT-Merge & 0.6066 & 0.5652 & 5.8187 & 0.3481 \\
        OPD       & 0.6446 & 0.6013 & 5.9943 & 0.3525 \\
        \bottomrule
    \end{tabularx}
\end{table}
Since the dual-teacher objective regresses the student toward a weighted combination of the two teachers' velocities, a natural training-free alternative is to merge the base and SFT velocity predictions directly at inference. Table~\ref{tab:velocity_merge} shows that this merging is effective: SFT-Merge improves both I--O and O--O consistency over the base and SFT models. However, OPD outperforms SFT-Merge on all four metrics, indicating that training on student-generated trajectories with an evolving multi-image teacher yields gains beyond a training-free combination of the two models. In addition, SFT-Merge evaluates both models at every denoising step, whereas OPD requires a single model at inference.

\subsection{SFT LoRA Scale Analysis}
\label{sec:lora_scale}
\begin{figure}[!tb]
    \centering
    \includegraphics[width=\columnwidth]{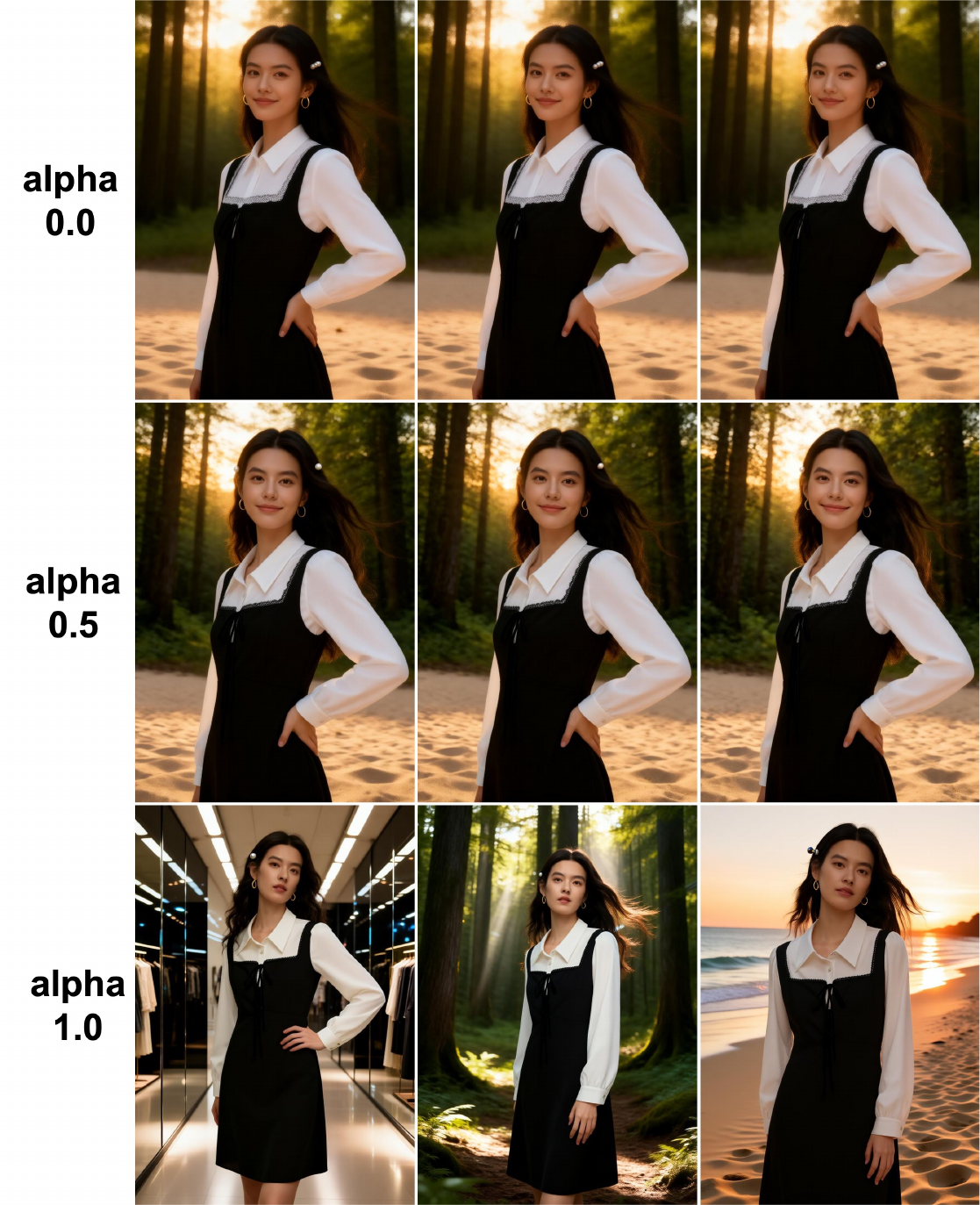}
    \vspace{-1.5em}
    \caption{Effect of LoRA scale on multi-image SFT. We rescale the SFT LoRA weights of the same model at inference with scale $s \in \{1.0, 0.5, 0.0\}$, where $s{=}1.0$ is the training setting and $s{=}0.0$ recovers the base model run in joint multi-image mode.}
    \label{fig:lora_scale}
\end{figure}
A straightforward way to mitigate the distribution shift introduced by SFT is to reduce the LoRA~\cite{hu2021lora} scale at inference. We examine this in Figure~\ref{fig:lora_scale} by rescaling the LoRA weights of the same SFT model with $s \in \{1.0, 0.5, 0.0\}$, where $s{=}1.0$ is the training setting and $s{=}0.0$ recovers the base model run in joint multi-image mode. We find that reducing the scale creates a mismatch between training and inference and causes generation to collapse: the model produces nearly identical images within a group, with backgrounds that blend the prompts of the different images. The distribution shift of SFT therefore cannot be resolved by simply rescaling the weights at inference; it stems from the shift induced by downstream-task training and the lack of single-image supervision.

\subsection{Cross-Image Leakage Analysis}
Table~\ref{tab:exp_main} shows that OPD reduces cross-image leakage on Qwen-Image-Edit-2511, although some leakage persists under joint cross-image modeling.
We discuss this issue from two perspectives.
First, leakage appears partly related to backbone capabilities, as it is negligible with Qwen-Image-2.1.
Second, dense cross-image attention may allow unrelated content to propagate across outputs.
We hypothesize that learnable sparse attention could mitigate this issue by selectively attending to tokens that support cross-image consistency while suppressing irrelevant cross-image interactions.

\subsection{OPD EMA Ratio}
Table~\ref{tab:ema} examines the EMA decay used to update the multi-image teacher during OPD. A decay of 0.9 provides the best overall balance among the tested values. Larger values slow teacher updates, potentially constraining refinement of the student's distribution, whereas smaller values allow more rapid fluctuations in the teacher's distribution.
% =========================================================
% Single-column EMA ablation table
% =========================================================
\begin{table}[!t]
    \centering
    \caption{
        Ablation study of EMA on the Human test set using Qwen-Image-Edit-2511 as the backbone. I--O and O--O are measured using ArcFace similarity.
    }
    \label{tab:ema}

    \footnotesize
    \setlength{\tabcolsep}{3pt}
    \renewcommand{\arraystretch}{1.12}

    \begin{tabularx}{\columnwidth}{@{}l *{4}{Y}@{}}
        \toprule
        \textbf{Method}
        & \textbf{I--O Consis}
        & \textbf{O--O Consis}
        & \textbf{LAION}
        & \textbf{CLIP-T}
        \\
        \midrule
        EMA $0.5$  & 0.6351 & 0.5930 & 5.9935 & 0.3520 \\
        EMA $0.8$  & 0.6374 & 0.5923 & 5.9847 & 0.3517 \\
        EMA $0.9$  & 0.6446 & 0.6013 & 5.9943 & 0.3525 \\
        EMA $0.99$ & 0.6208 & 0.5925 & 5.8165 & 0.3515 \\
        \bottomrule
    \end{tabularx}
\end{table}

\subsection{OPD Loss Weight}
Table~\ref{tab:teacher2_weight_ablation} compares different loss-weight schedules. Fixed assigns the multi-image teacher a constant weight across all noise levels, whereas Linear interpolates between two endpoint weights from high to low noise. Fixed 0.2 provides insufficient multi-image supervision, resulting in noticeably lower output consistency, while Fixed 0.8 slightly compromises reference fidelity. Linear $0.8 \to 0.2$ achieves the best overall balance, consistent with emphasizing cross-output structural consistency at high noise and fine-grained reference fidelity at low noise. Reversing the schedule to Linear $0.2 \to 0.8$ reduces performance, further supporting the chosen weighting direction. Our exploration is limited to simple schedules. Adapting the weights to the complementary strengths of the two teachers offers a promising direction for further improvement.
% =========================================================
% Teacher 2 loss-weight ablation table
% =========================================================
\begin{table}[!t]
    \centering
    \caption{Ablation study of the multi-image teacher's loss-weight schedule during OPD on the Human test set using Qwen-Image-Edit-2511. Fixed uses a constant weight, while Linear varies it linearly from high to low noise levels. The base teacher's weight is one minus the multi-image teacher's weight. I--O and O--O are measured using ArcFace similarity.}
    \label{tab:teacher2_weight_ablation}

    \footnotesize
    \setlength{\tabcolsep}{3pt}
    \renewcommand{\arraystretch}{1.12}

    \begin{tabularx}{\columnwidth}{@{}l *{4}{Y}@{}}
        \toprule
        \textbf{Schedule}
        & \textbf{I--O}
        & \textbf{O--O}
        & \textbf{LAION}
        & \textbf{CLIP-T} \\
        & \textbf{Consis}
        & \textbf{Consis}
        & & \\
        \midrule
        Fixed $0.2$
        & 0.6189 & 0.5795 & 5.9799 & 0.3503 \\

        Fixed $0.5$
        & 0.6295  & 0.5894 & 5.9395  & 0.3510 \\

        Fixed $0.8$
        & 0.6259 & 0.5914 & 5.9565 & 0.3524 \\

        Linear $0.2 \to 0.8$
        & 0.6169 & 0.5707 & 5.9894 & 0.3500 \\
        
        Linear $0.8 \to 0.2$
        & 0.6446 & 0.6013 & 5.9943 & 0.3525 \\
        \bottomrule
    \end{tabularx}
\end{table}

\subsection{Additional Qualitative Results}
\begin{figure*}[!t]
    \centering
    \includegraphics[width=\textwidth]{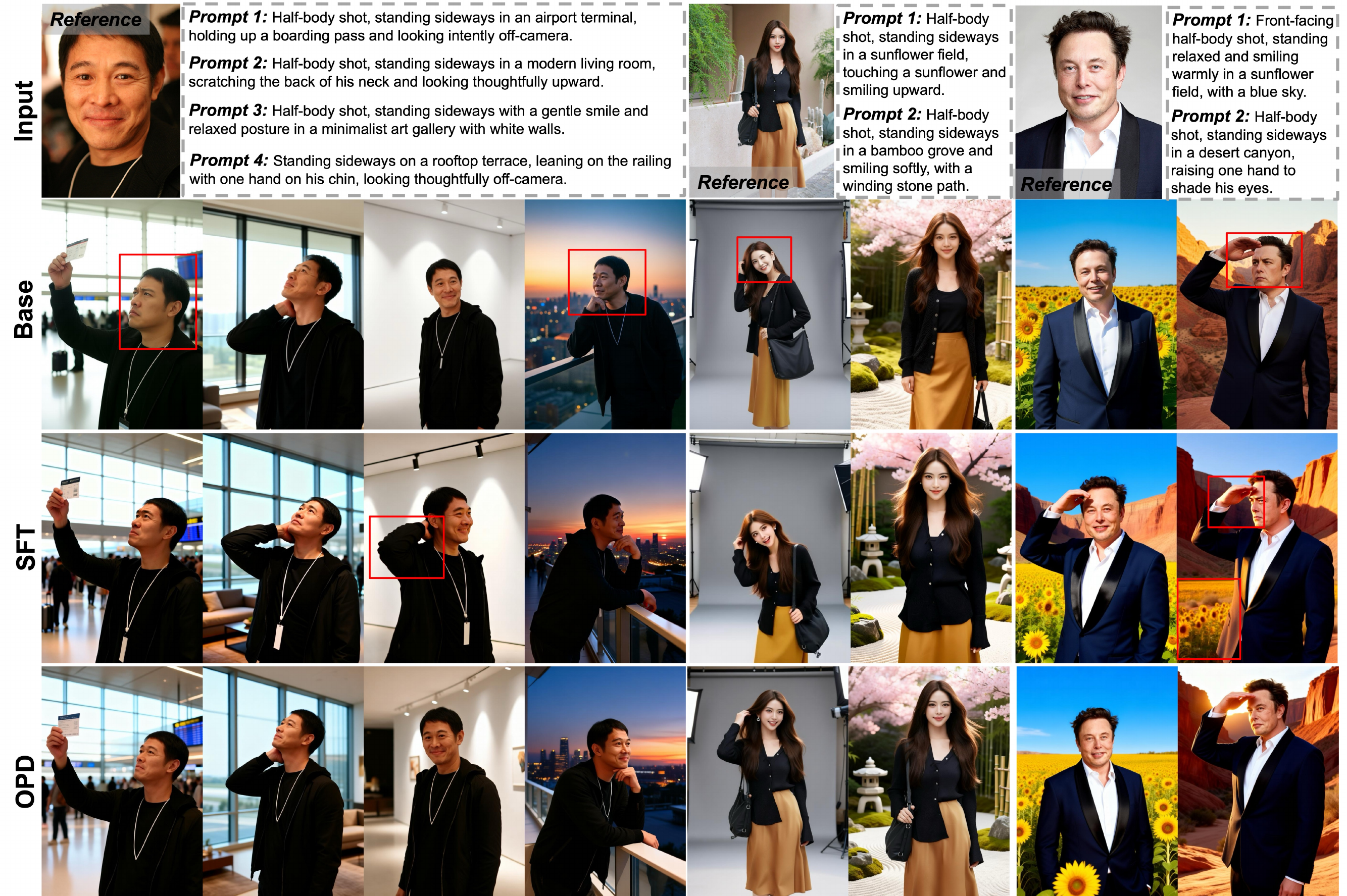}
    \vspace{-1.5em}
    \caption{Additional qualitative comparisons with Qwen-Image-Edit-2511.}
    \label{fig:qwen_image_1_1}
\end{figure*}

\begin{figure*}[!t]
    \centering
    \includegraphics[width=\textwidth]{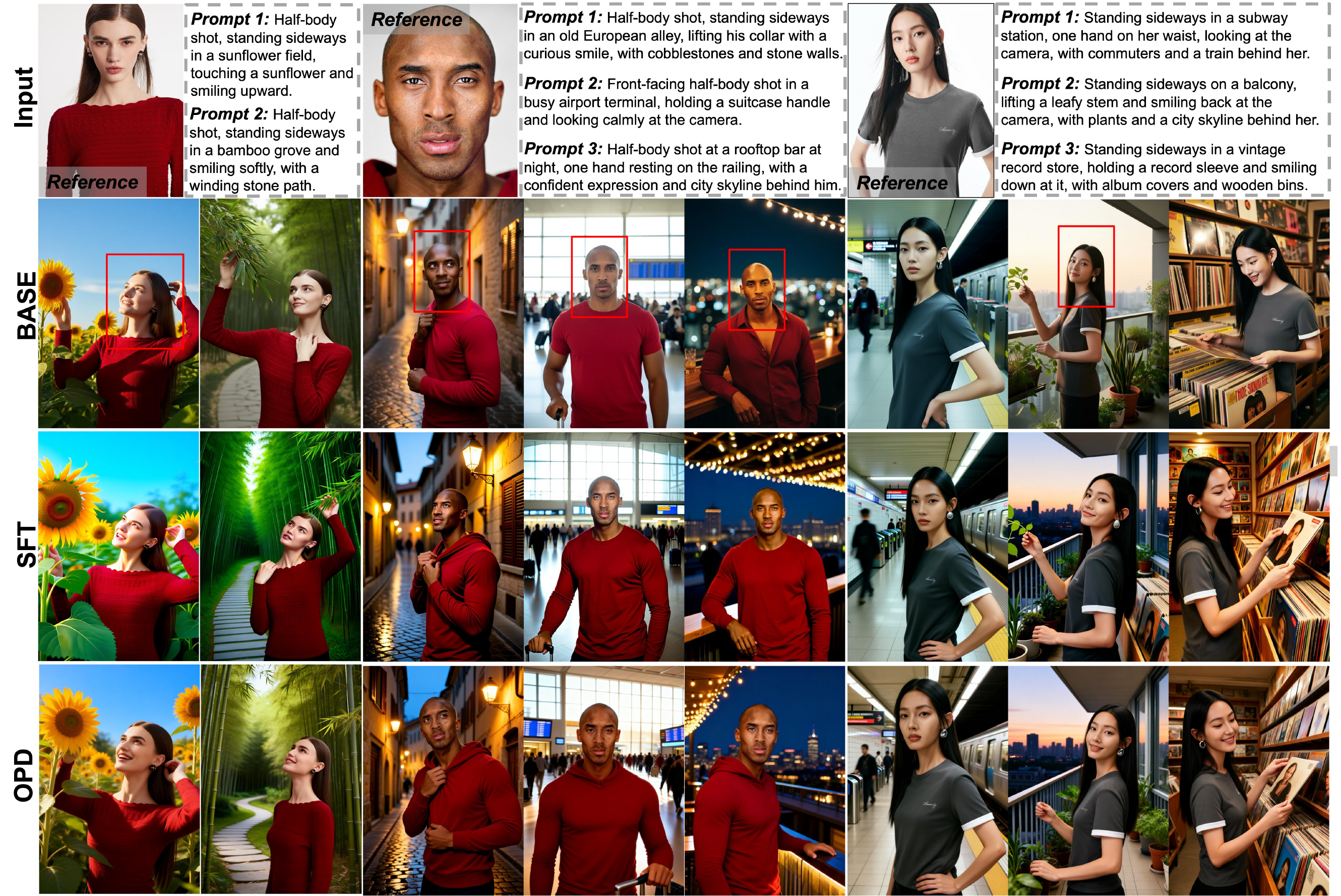}
    \vspace{-1.5em}
    \caption{Additional qualitative comparisons with Qwen-Image-Edit-2511.}
    \label{fig:qwen_image_1_2}
\end{figure*}

\begin{figure*}[!t]
    \centering
    \includegraphics[width=\textwidth]{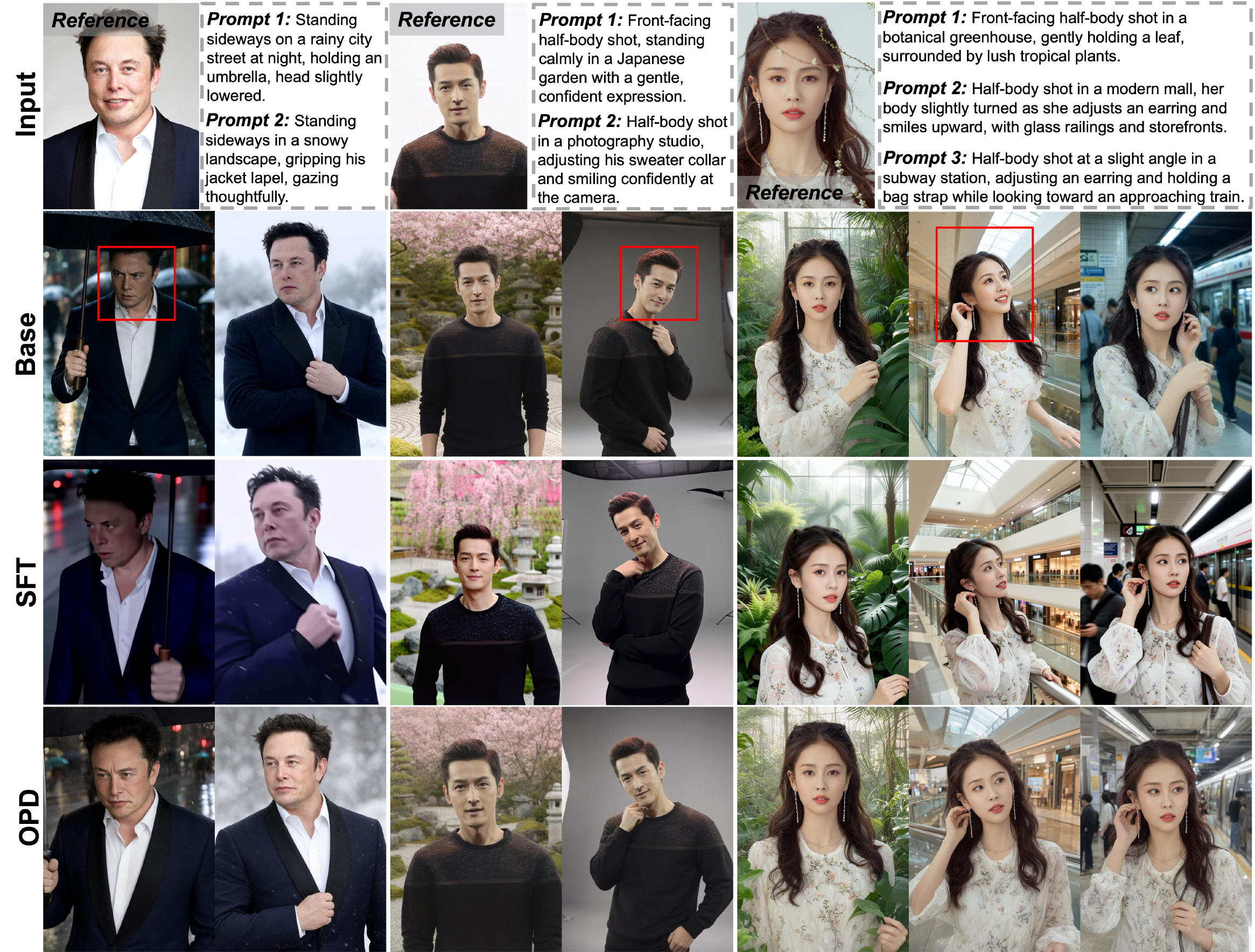}
    \vspace{-1.5em}
    \caption{Additional qualitative comparisons with Qwen-Image-2.1.}
    \label{fig:qwen_image_21_1}
\end{figure*}

\begin{figure*}[!t]
    \centering
    \includegraphics[width=\textwidth]{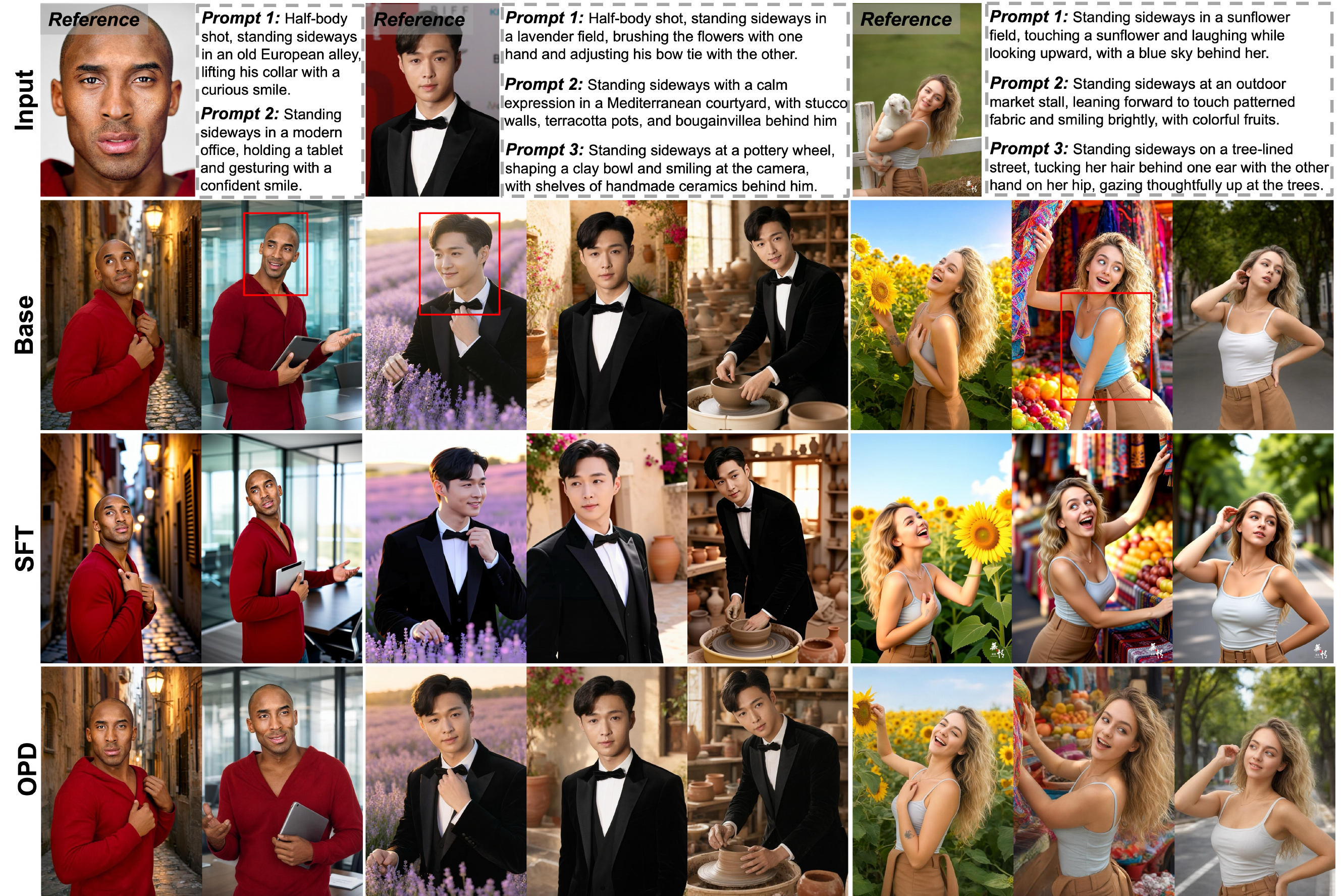}
    \vspace{-1.5em}
    \caption{Additional qualitative comparisons with Qwen-Image-2.1.}
    \label{fig:qwen_image_21_2}
\end{figure*}

Figures~\ref{fig:qwen_image_1_1}--\ref{fig:qwen_image_21_2}
provide additional qualitative comparisons, with red boxes
highlighting limitations of the base and SFT models.
The examples cover diverse reference images and substantial variations in scene, action, and expression across prompts within each group. The base model often exhibits inconsistencies in subject identity, clothing, and visual style. Multi-image SFT partially alleviates these issues but can degrade image quality. The OPD model achieves the best overall balance across these aspects, demonstrating that our framework extends a pretrained single-image model to multi-image generation while largely preserving its original capabilities.

\section{Instruction Template}
We provide an instruction template for assessing facial identity consistency between two images in Table~\ref{tab:appearance-consistency-prompt}. Detailed evaluations across all dimensions are available in the supplementary material.

\label{sec:instruction}
% table.tex
% Add to the preamble of your main document:
%   \usepackage{booktabs}
%   \usepackage{tabularx}
%
% Insert the table:
%   \input{table}
%
% Reference it in the text:
%   Table~\ref{tab:appearance-consistency-prompt}
%
% This is an input fragment, not a standalone LaTeX document.
% The table* environment spans both columns in a two-column paper.
% In a single-column paper, table* may be replaced with table.

\begin{table*}[t]
\centering
\caption{Instruction template for evaluating character appearance consistency between two images.}
\label{tab:appearance-consistency-prompt}
\small
\setlength{\tabcolsep}{6pt}
\renewcommand{\arraystretch}{1.08}
\begin{tabularx}{\textwidth}{@{}>{\raggedright\arraybackslash\bfseries}p{0.14\textwidth} >{\raggedright\arraybackslash}X@{}}
\toprule
Component & \textbf{Instruction} \\
\midrule
Task &
Compare TWO AI-generated portraits for character appearance consistency.
Score 0--3; use $-1$ only when meaningful comparison is impossible.
\\
\midrule
Comparison criteria &
\textbf{Eyes:} shape, spacing, tilt, eyelids, and inner/outer corners.\par
\textbf{Nose:} bridge width, tip shape, nostril shape and width.\par
\textbf{Mouth:} width, lip contours, and upper/lower lip proportions.\par
\textbf{Face:} length-to-width ratio, cheekbones, jaw contour, and chin shape.\par
\textbf{Brows:} shape, thickness, spacing, and position.\par
\textbf{Hair:} hairstyle, hairline, length, color, texture, and volume.\par
\textbf{Makeup:} placement, color, intensity, and contours.\par
\textbf{Facial hair:} shape, distribution, density, and color.
\\
\midrule
Rules &
\textbf{1.} Evaluate all criteria together without assigning a fixed priority.
Judge visible differences by their extent and significance.\par\smallskip
\textbf{2.} Account for angle, expression, lighting, and partial occlusion.
These alone must not lower the score. Ignore clothing and background.\par\smallskip
\textbf{3.} Hidden or unclear features are neither matches nor conflicts.
Compare what is meaningfully visible; do not penalize uncertainty.\par\smallskip
\textbf{4.} Overall resemblance or absence of obvious conflict is insufficient
for 3. Require positive, fine-grained agreement across multiple
comparable regions. Check for subtle differences before scoring.\par\smallskip
\textbf{5.} Lower scores require specific visible differences that presentation
changes cannot reasonably explain. Do not invent differences.
\\
\midrule
Scores &
\textbf{3:} High fine-grained consistency. Multiple comparable regions closely
match in shape, proportions, placement, and appearance details,
including hair, makeup, and facial hair where visible.
No meaningful visible discrepancies remain.
Full visibility and pixel-level identity are not required.\par\smallskip
\textbf{2:} Broadly consistent, but close inspection reveals limited differences
in facial features, hair, makeup, or facial hair.
Identify actual differences; uncertainty alone does not justify 2.\par\smallskip
\textbf{1:} A major discrepancy or several clear differences substantially
weaken overall appearance consistency.\par\smallskip
\textbf{0:} Widespread major differences dominate the overall appearance.\par\smallskip
$\mathbf{-1}$\textbf{:} Too little comparable information to judge.
Mild occlusion or a different angle alone does not qualify.
\\
\midrule
Output &
Output ONLY one JSON object, with \texttt{"reason"} before \texttt{"score"}.
Write one concise English sentence citing specific visible evidence.\par
For 3, identify fine-grained matches across multiple regions.\par
For 0--2, identify the actual differences supporting the score.\par
For $-1$, state what prevents meaningful comparison.\par\smallskip
\texttt{\{"reason": "\textless reasoning in English\textgreater", "score": \textless integer\textgreater\}}
\\
\bottomrule
\end{tabularx}
\end{table*}

% 只收录补充材料中引用的文献
% {
%     \small
%     \bibliographystyle{ieeenat_fullname}
%     \bibliography{main}
% }

\end{document}